\pdfoutput=1
\documentclass[10pt,twocolumn,letterpaper]{article}

\usepackage[pagenumbers]{cvpr}

\usepackage[T1]{fontenc}
\usepackage{array}
\usepackage{multirow}
\usepackage{tabularx}
\usepackage{enumitem}
\usepackage{tikz}
\usetikzlibrary{arrows.meta,positioning,fit,calc}
\usepackage{pgfplots}
\pgfplotsset{compat=1.18}
\usepackage{listings}
\usepackage{colortbl}
\usepackage{adjustbox}
\usepackage{amssymb}
\usepackage{caption}
\ifdefined\pdfsuppressptexinfo
\fi

\definecolor{cvprblue}{rgb}{0.21,0.49,0.74}
\definecolor{maskblue}{RGB}{37,91,133}
\definecolor{textorange}{RGB}{173,92,28}
\definecolor{draftred}{RGB}{140,38,38}
\definecolor{lightblue}{RGB}{234,243,248}
\definecolor{lightorange}{RGB}{252,242,230}
\definecolor{resultred}{HTML}{E67C73}
\definecolor{resultyellow}{HTML}{FFD666}
\definecolor{resultgreen}{HTML}{57BB8A}
\newcommand{\scorecolor}[2]{%
  \pgfmathsetmacro{\scorelevel}{min(1,max(0,#1/#2))}%
  \ifdim\scorelevel pt<0.5pt
    \pgfmathsetmacro{\scoremix}{200*\scorelevel}%
    \xdef\scoremix{\scoremix}%
    \cellcolor{resultyellow!\scoremix!resultred}%
  \else
    \pgfmathsetmacro{\scoremix}{200*(\scorelevel-0.5)}%
    \xdef\scoremix{\scoremix}%
    \cellcolor{resultgreen!\scoremix!resultyellow}%
  \fi
}
\newcommand{\scorecell}[2]{\scorecolor{#1}{#2}#1}
\newcommand{\scorebest}[2]{\scorecolor{#1}{#2}\textbf{#1}}
\newcommand{\scoresecond}[2]{\scorecolor{#1}{#2}\underline{#1}}
\newcommand{\method}{LesionParse} %
\newcommand{\papertitle}{LesionParse: Learning 3D Lesion Segmentation from Masks and Routine Radiology Reports through Visual Understanding}
\newcommand{\tumordata}{TotalTumors}

\newcolumntype{Y}{>{\raggedright\arraybackslash}X}
\renewcommand{\paragraph}[1]{\vspace{0.35em}\noindent\phantomsection\textbf{#1.}\hspace{0.4em}}

\usepackage[
    pagebackref,
    breaklinks,
    colorlinks,
    allcolors=cvprblue
]{hyperref}
\hypersetup{
    pdftitle={\papertitle},
    pdfauthor={Maximilian Rokuss, Jeya Maria Jose Valanarasu, Naoto Usuyama, Juan Manuel Zambrano Chaves, Theodore Zhengde Zhao, Reuben Tan, Cliff Wong, Jaspreet Bagga, Guanghui Qin, Sheng Zhang, Wen-wai Yim, Sam Preston, Alejandro Lozano, Yannick Kirchhoff, Carlo Bifulco, Rom Leidner, Mu Wei, Jianfeng Gao, Klaus Maier-Hein, Tristan Naumann, Hoifung Poon}
}

\newcommand{\suppref}[1]{Supp.~\ref{#1}}

\title{\vspace{-1.5em}\papertitle}
\renewcommand{\thetitle}{\papertitle}

\author{%
Maximilian Rokuss\textsuperscript{1,2,*,\textdagger} \quad
Jeya Maria Jose Valanarasu\textsuperscript{1,*} \quad
Naoto Usuyama\textsuperscript{1} \\
Juan Manuel Zambrano Chaves\textsuperscript{1} \quad
Theodore Zhengde Zhao\textsuperscript{1} \quad
Reuben Tan\textsuperscript{1} \quad
Cliff Wong\textsuperscript{1} \\
Jaspreet Bagga\textsuperscript{1} \quad
Guanghui Qin\textsuperscript{1} \quad
Sheng Zhang\textsuperscript{1} \quad
Wen-wai Yim\textsuperscript{1} \quad
Sam Preston\textsuperscript{1} \\
Alejandro Lozano\textsuperscript{1,3} \quad
Yannick Kirchhoff\textsuperscript{2} \quad
Carlo Bifulco\textsuperscript{4,5} \quad
Rom Leidner\textsuperscript{5} \quad
Mu Wei\textsuperscript{1} \\
Jianfeng Gao\textsuperscript{1} \quad
Klaus Maier-Hein\textsuperscript{2} \quad
Tristan Naumann\textsuperscript{1} \quad
Hoifung Poon\textsuperscript{6} \\[4pt]
{\normalsize \textsuperscript{1}Microsoft Research \quad
\textsuperscript{2}German Cancer Research Center (DKFZ) \quad
\textsuperscript{3}Stanford University \quad
\textsuperscript{4}Providence Genomics} \\
{\normalsize \textsuperscript{5}Earle A. Chiles Research Institute, Providence Cancer Institute \quad
\textsuperscript{6}Recursion} \\[3pt]
{\small\texttt{maximilian.rokuss@dkfz-heidelberg.de}}
}

\begin{document}
\setcounter{dbltopnumber}{1}

\twocolumn[{%
\renewcommand\twocolumn[1][]{#1}%
\maketitle
\vspace{-1.2em}
\begin{center}
    \captionsetup{type=figure,hypcap=false}
    \includegraphics[width=\textwidth]{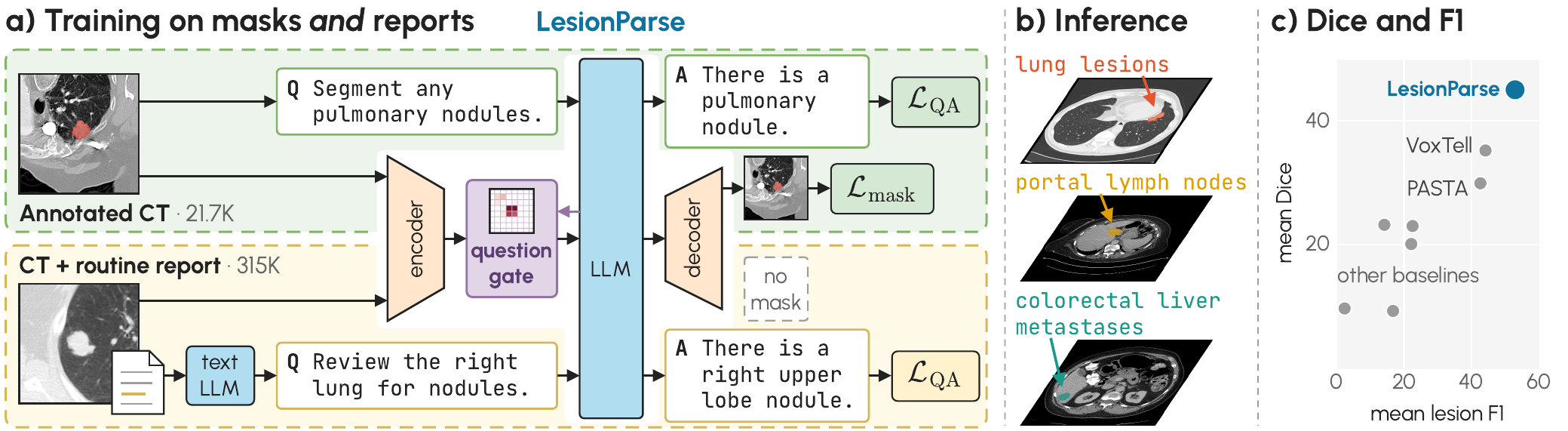}

    \vspace{-0.5em}

    \captionof{figure}{
        \textbf{\method{} learns lesion segmentation from annotated masks \emph{and}
        routine reports.}
       \textit{a)} Annotated CT scans and routine CT--report pairs are unified through question answering. A query-conditioned spatial gate focuses 3D image features on relevant regions, enabling \method{} to answer questions and segment lesions. Voxel-annotated scans supervise both outputs, while reports supervise only the answers.
\textit{b)} At inference, a natural-language query specifies the lesions to segment, as demonstrated on public CT scans.
        \textit{c)} \method{} outperforms all prior models in both segmentation
        (Dice) and lesion detection (F1), averaged over the cohorts of
        \cref{tab:main_results}.
    }
    \label{fig:teaser}
    \vspace{0.6em}
\end{center}
}]

{\let\thefootnote\relax\footnotetext{\textsuperscript{*}Equal contribution. \textsuperscript{\textdagger}Work done as an intern at Microsoft Research.}}

\begin{abstract}
Delineating lesions in 3D CT underpins cancer staging and treatment monitoring, but models generally learn this task from annotated voxel masks, which are costly and teach models where lesions are without necessarily teaching them what they represent. In contrast, routine radiology reports provide rich, largely untapped clinical supervision, describing the location, appearance, and characteristics of lesions, as well as clinically relevant negative findings. Yet only a small fraction of CT exams have segmentation masks, while most have reports. We present \method{}, a framework that learns 3D lesion segmentation jointly from both sources through visual understanding. 
We formulate segmentation and report understanding as question answering, so that the model learns what to look for alongside where to segment. To connect these tasks, we introduce query-conditioned spatial gates that focus shared 3D features on relevant regions, so that report answers train the same features from which masks are decoded.
Trained on 21.7K annotated volumes and 315K
real-world CT--report pairs from 70K cancer patients, \method{} sets a new state of the art on seven
held-out CT cohorts, surpassing the previous best model by 9.8 mean Dice
and 8.8 lesion-wise detection F1. 
It nearly doubles the strongest prior model when asked separately for primary tumors, lymph nodes, and metastases in the same scan, and leads at every rarely annotated anatomical site. Compared with training on masks alone, adding reports raises Dice on unseen cohorts by up to 3.8 points, and the model's answers agree with held-out reports at 67.1 RadFact F1. Code and model are available at \url{https://github.com/prov-lesionparse/LesionParse}.
\end{abstract}
\section{Introduction}
\label{sec:introduction}

Cancer incidence is projected to rise by 47\% by 2040~\cite{sung2021globocan}.
CT imaging plays a central role in cancer care, from the initial detection and staging of tumors to monitoring their response to treatment. Patients undergo repeated CT scans throughout treatment to track changes in the primary tumor, involved lymph nodes, and distant metastases. These findings determine cancer stage~\cite{brierley2017tnm}, while changes in lesion size help assess treatment response~\cite{eisenhauer2009recist}. Automating these assessments to assist clinicians requires identifying and precisely delineating each lesion in 3D. A clinically useful model must therefore segment lesions throughout the body and allow clinicians to specify targets by their anatomical location and lesion type. While organ segmentation has advanced considerably, with models capable of delineating over 100 anatomical structures across the body~\cite{wasserthal2023totalsegmentator,he2025vista3d}, lesion segmentation remains far more challenging. Lesion segmentation masks are costly, with up to an hour of radiologist time per structure and CT~\cite{li2024abdomenatlas}, and existing datasets cover only a limited range of organs, use inconsistent label definitions, and rarely distinguish between lesion types. Text-promptable models~\cite{zhao2025sat,zhao2025biomedparse,rokuss2026voxtell} offer a promising direction by allowing clinicians to specify targets in natural language rather than clicks or boxes. However, their ability to recognize and segment diverse lesions remains constrained by the limited supervision available from annotated datasets.\\

\noindent Masks also carry only part of the information: they teach a model which voxels
to label, but have no understanding of what these voxels represent. For example, they do not explain why a hypodense focus is a metastasis rather than a cyst, which lymph node is pathological, or whether an organ is unremarkable. Radiologists document precisely this information in routine reports, which accompany virtually every clinical CT, describing each finding, its location and appearance, and what is \emph{not} present.
Hospitals store millions of them, whereas the largest public lesion datasets
contain at most tens of thousands of scans, mostly of a few abdominal organs and
often with AI-generated, manually revised masks~\cite{li2024abdomenatlas,li2025pants}. Public CT--report datasets often cover a single body region~\cite{hamamci2026ctrate,blankemeier2026merlin} or derive their reports from masks~\cite{bassi2025radgpt}. Routine reports thus carry a supervision signal beyond pixels, but no
delineations, and current methods exploit them only partially. %
Current \textbf{report-supervised segmentation}~\cite{bassi2025rsuper,bassi2026rtsuper,subramanian2026openended}
first translates reports into hand-designed targets for the predicted mask,
such as lesion counts, sizes, and locations, pseudo-masks, or the slices
containing a finding, so supervision is limited to what such targets can
express. \textbf{Vision--language segmentation
models}~\cite{lai2024lisa,bai2024m3d,huang2025medplib,wu2026unibiomed} connect
a language model to a mask decoder, but language only specifies the target:
segmentation is learned from masks, and the dense features that the decoder
reads do not depend on the query.\\

\noindent We introduce \method{}, a framework that learns 3D lesion segmentation from
real-world data by having the model understand a scan in language before it
segments it (\cref{fig:teaser}). CT volumes with lesion masks provide questions, answers, and segmentation masks, while for CT volumes with routine reports, a language model converts the reports into questions and answers describing localized findings. By learning to both answer questions and segment lesions, \method{} uses masks to learn precise delineation and language supervision to develop a broader understanding of what it sees, including healthy anatomy, benign findings, and clinically relevant distinctions that segmentation masks alone cannot capture. %
We train \method{} on 48 annotated CT segmentation datasets with heterogeneous labels and 315K real-world CT--report pairs from Providence, a health network of 1,000+ clinics across seven US states, covering diverse cancer types, body regions, and lesion presentations. For language supervision to improve segmentation, it must directly influence the visual features used to delineate lesions. Once an encoder has embedded the
CT, \emph{query-conditioned spatial gates} reweight its features
toward the regions relevant to the question, much like a question-specific
attention map. Both outputs read these gated
features: a language model answers from them, and a mask decoder delineates the target from them.
Although report-derived answers lack segmentation masks, they still guide the model toward relevant regions and shape its visual representations. \\

\noindent Across seven held-out CT cohorts, ranging from single organs to whole-body
oncologic CT, \method{} sets a new state of the art against fixed-output,
text-promptable, and report-supervised models. It is the best model at each of
six rarely annotated anatomical sites, including three that are out of
distribution even for \method{}. When asked separately for the primary tumor, involved nodes, or metastases in the same scan, it nearly doubles the best prior model, and its agreement with two radiologists approaches their agreement with each other. We further show that, compared with training on masks alone, reports raise Dice on unseen cohorts by up to 3.8 points, and that this gain largely
vanishes when report answers cannot update the visual features. In summary, our
contributions are:

\begin{itemize}[leftmargin=*,itemsep=1pt,topsep=2pt]
  \item \textbf{Learning segmentation by visual understanding:} a framework that
  learns 3D lesion segmentation jointly from 21.7K annotated volumes of 48 datasets and
  315K routine CT--report pairs, unified by a single question--answer interface. %
  \item \textbf{Query-conditioned spatial gating:} a lightweight mechanism that
  focuses the visual features on the regions relevant to each question, so that
  answering and segmentation reinforce each other. It improves Dice on unseen
  cohorts by 4.2 points and grounds the answers more firmly in the image.
  \item \textbf{State of the art in segmentation and detection:} \method{}
  surpasses the previous state of the art by 9.8 Dice and 8.8 lesion-wise F1 on seven
  held-out CT cohorts and leads at rarely annotated sites and on co-occurring
  lesion types.
\end{itemize}
\section{Related Work}
\label{sec:related_work}

\paragraph{Text-promptable 3D segmentation}
While generic segmentation models~\cite{isensee2021nnunet,wasserthal2023totalsegmentator,he2025vista3d}
work on a predefined set of structures, and spatially prompted
models~\cite{wang2025sammed3d,ma2025medsam2,isensee2025nninteractive,rokuss2025lesionlocator,roy2023sammd}
require a click or box per instance, text-promptable models instead specify the
target in language. Prompts can range from class names~\cite{liu2023clipuniversal}
and lesion attribute descriptions~\cite{jiang2024zept,jiang2025malenia} to
large vocabularies and free text~\cite{zhao2025sat,du2024segvol,zhao2025biomedparse,li2026openvocabct,rokuss2026voxtell}.
They encode the prompt with a frozen or contrastively trained text encoder and
learn segmentation from voxel masks alone, so routine reports cannot train them.

\paragraph{Language models that emit masks}
LISA~\cite{lai2024lisa} decodes masks from a \texttt{[SEG]} token of a
multimodal language model, and follow-ups add grounded conversation or reuse
the language model's visual features in the mask
decoder~\cite{rasheed2024glamm,ren2024pixellm,zhang2024psalm}. Medical variants
operate mostly in 2D~\cite{huang2025medplib,wu2026unibiomed,wang2025citrusv}.
In 3D, the token either prompts a separately encoded
segmenter~\cite{bai2024m3d,xing2026medvlsam2} or is decoded from a single-scale
vision transformer shared with the language model~\cite{hao2025r1seg3d}. In all of
them, language selects the target, while segmentation is learned from masks on
image features that do not depend on the prompt. Referring segmentation and grounded
detection in natural images fuse text into the visual
encoder~\cite{yang2022lavt,li2022glip}, but also learn from masks or boxes. %

\paragraph{Reports as supervision for dense prediction}
Vision--language pretraining aligns 3D CT with reports globally or per anatomy
or concept~\cite{hamamci2026ctrate,blankemeier2026merlin,shui2025fvlm,khlaut2026jolia,park2026glint},
but adding report generation as an objective changes downstream segmentation
little~\cite{wald2025colipri}. In natural images, by contrast, captioning objectives improve localization, both as visual
pretraining~\cite{desai2021virtex,wan2024locca} and when trained jointly with a
detector~\cite{fu2025llmdet}. Closer to our goal, R-Super converts reported
tumor counts, sizes, and locations into segmentation
losses~\cite{bassi2025rsuper,bassi2026reportsupervision}, RT-Super distills
report-informed pseudo-masks~\cite{bassi2026rtsuper}, and Subramanian
\etal~\cite{subramanian2026openended} train a slice-wise promptable segmenter
with report-mined slice labels. All of them translate reports into spatial
targets for the mask. We instead keep reports in their original medium,
language: free-text answers supervise the question-gated 3D features that the
mask decoder reads, so that what no spatial target can express, such as a
lesion's appearance or its distinction from benign mimics, also becomes
training signal.
\section{LesionParse}
\label{sec:method}

\begin{figure*}[t]
  \centering
  \includegraphics[width=\textwidth]{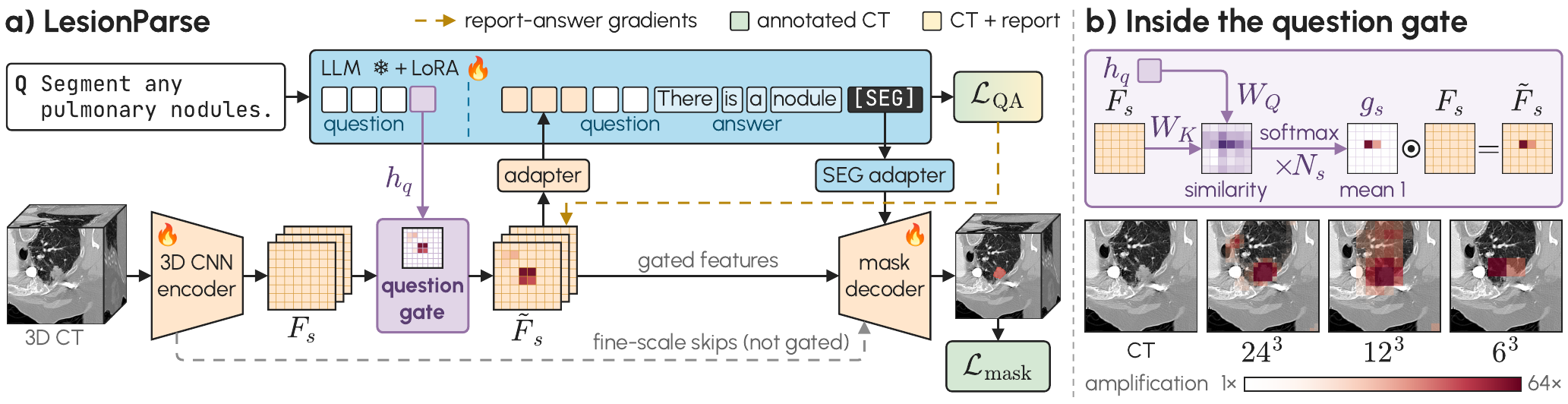}
  \caption{\textbf{Overview of \method{}.}
  \textit{a)} First, the LLM encodes the question into $h_q$, which conditions
  the image features in the question gate. Both the answer and the mask are then
  read from the gated features. Masks supervise the segmentation at full
  resolution, and reports also supervise the image encoder and the gate through
  the gradients of their answers (dashed).
  \textit{b)} The question state $h_q$ attends over $F_s$, and the attention
  weights act as a heatmap that amplifies the queried finding, here a nodule, at
  all three scales.}
  \label{fig:method}
\end{figure*}

\method{} learns text-promptable 3D lesion segmentation in CT from masks and
language. Given a CT volume $x$ and a free-text question $q$, it returns a
short answer $\hat a$, which states whether the requested finding is present,
and a binary mask $\hat m$ of that finding. The question may name a lesion type, an organ,
or a body region (\eg ``\textit{Segment the primary tumor.}''), so one model
segments all lesions in a scan or singles out one type, independent of the
organ. \method{} consists of a 3D convolutional image encoder, a large language
model (LLM), and a mask decoder (\cref{fig:method}a). To learn from masks and reports alike, it poses every training example as a question that the model
answers before it segments, so that both sources share one interface
(\cref{sec:formulation}), and it derives the answer and the mask from the same
question-conditioned image features (\cref{sec:gating,sec:readouts}), so that
both losses supervise these features (\cref{sec:optimization}).

\subsection{Ask: One Interface for Masks and Reports}
\label{sec:formulation}
Every training example is a question $q$ about a CT crop $x$ with a reference
answer $a$. Annotated volumes additionally provide the mask $m$ of the
requested finding, whereas reports provide only the question and its answer
(\cref{sec:data}). This yields two training sets:
\begin{equation}
  \mathcal D_{\mathrm{mask}}=\{(x,q,a,m)\},\qquad
  \mathcal D_{\mathrm{rep}}=\{(x,q,a)\}.
  \label{eq:data}
\end{equation}
\method{} first answers the question and then segments: after the answer, the
language model emits a segmentation token \texttt{[SEG]}, whose hidden state
$h_{\mathrm{SEG}}$ is used by the mask decoder to generate an output segmentation mask. If the requested finding is absent, the answer says so and the target mask is empty.
Segmentation thus becomes a visual question answering task with an additional mask output. This allows any source that can pose a question about a CT, from annotated datasets with
heterogeneous labels to routine reports, to be used to supervise the same model. At
inference, \method{} receives only the CT and the question.

\subsection{Look: Question-Gated Image Features}
\label{sec:gating}

The image encoder $E$ is a residual 3D CNN, as convolutional networks remain the strongest backbones for volumetric segmentation, especially of lesions~\cite{bassi2024touchstone,isensee2024nnunetrevisited}. It maps the $192^3$ crop $x$ to feature maps $F_s$ on grids of $s^3$ embeddings, from $s=192$ down to $s=6$. A question-only pass of the LLM encodes $q$ into the hidden state $h_q$ of its last token. Inspired by concept queries for CT--report alignment~\cite{park2026glint,khlaut2026jolia}, we let $h_q$ attend over all $N_s=s^3$ embeddings for each of the three coarsest maps, $s\in\{24,12,6\}$ (\cref{fig:method}b).  Instead of pooling the features into a vector, as cross-attention does, we use the attention weights themselves as a spatial gate:
\begin{equation}
  \tilde F_s=g_s\odot F_s,\qquad
  g_s=N_s\cdot\mathrm{Attn}_s\bigl(h_q,F_s\bigr),
  \label{eq:gate}
\end{equation}
where $\mathrm{Attn}_s$ is the single-head softmax attention of $h_q$ over the
embeddings of $F_s$. The gate is scaled by $N_s$ to have a mean of 1. Hence, a uniform gate leaves the features unchanged, and values above or below one amplify or suppress
them. The gate thus redistributes emphasis within the crop rather than
predicting a lesion. As it depends only on the image and the
question, it guides the language model where to look before responding. 

\subsection{Answer, Then Segment} 
\label{sec:readouts}

The gated maps $\tilde F_s$ are used to generate both outputs. For the free-text answer, 
an adapter brings them to a common $12^3$ grid and average-pools them to 512 visual tokens $V$ (\suppref{sec:supp_implementation}). The LLM uses them to generate the answer to $q$, followed by \texttt{[SEG]}, and thus sees the image only through the gated features. For the mask, the U-Net decoder $D$ combines the lower-resolution gated maps $\tilde F_{\le24}$ with the ungated features $F_{\ge48}$, which keep fine detail. At every stage, features are conditioned on $h_{\mathrm{SEG}}$, as in \cite{rokuss2026voxtell}:
\begin{equation}
  \hat a=\mathrm{LLM}\bigl(V,q\bigr),\qquad
  \hat m=D\bigl(\tilde F_{\le24},F_{\ge48};\,h_{\mathrm{SEG}}\bigr).
  \label{eq:readouts}
\end{equation}
\noindent The language model thus steers segmentation twice: $h_q$ decides which image
features are amplified, and $h_{\mathrm{SEG}}$, computed after the answer,
tells the decoder what to delineate.

\subsection{Learn: Two Sources with Shared Features}
\label{sec:optimization}

Both sources are trained jointly. The next-token cross-entropy $\mathcal L_{\mathrm{QA}}$ supervises the answer of every example, and for voxel-annotated examples, a Dice and cross-entropy loss $\mathcal L_{\mathrm{mask}}$ additionally supervises the mask:
\begin{equation}
\mathcal L=\mathcal L_{\mathrm{mask}}+\lambda\,\mathcal L_{\mathrm{QA}},
  \label{eq:loss}
\end{equation}
where $\lambda$ weights the answers of each source by its share of the batch, which mixes both sources from the first update (\suppref{sec:supp_implementation}). Because both outputs read the same gated features, supervision from either task benefits the other (dashed paths in \cref{fig:method}a). Report answers come without masks, yet their gradients reach the gates and the image encoder through the visual tokens and teach the model where clinically relevant findings lie and what they look like. Blocking these gradients removes most of the gain from reports (\suppref{sec:supp_factorial}). Conversely, the mask loss updates the LLM through $h_q$ and $h_{\mathrm{SEG}}$. \method{} thus learns to understand and delineate lesions in the same features.
\section{Data and Question Construction}
\label{sec:data}
\begin{table*}[t]
  \centering
  \small
  \setlength{\tabcolsep}{2.2pt}
  \renewcommand{\arraystretch}{1.1}
  \newcommand{\ci}[2]{{\scriptsize\,[#1,\,#2]}}
  \newcommand{\sub}[1]{{\scriptsize\color{black!60}#1}}\newcommand{\m}[1]{{\footnotesize #1}}
  \begin{adjustbox}{max width=\textwidth}
  \begin{tabular}{l cc!{\hspace{2pt}}cc!{\hspace{2pt}}cc!{\hspace{2pt}}cc!{\hspace{2pt}}cc!{\hspace{2pt}}c!{\hspace{2pt}}cc @{\hspace{6pt}} cc}
    \toprule
    & \multicolumn{2}{c}{TumorMap} & \multicolumn{2}{c}{NLSTseg} & \multicolumn{2}{c}{WORC}
    & \multicolumn{2}{c}{PanTrack} & \multicolumn{2}{c}{Radboud} & NCI-MATCH
    & \multicolumn{2}{c}{\tumordata{}} & \multicolumn{2}{c}{\textbf{Mean}}\\[-2pt]
    & \multicolumn{2}{c}{\sub{Lung}} & \multicolumn{2}{c}{\sub{Lung}} & \multicolumn{2}{c}{\sub{Liver}}
    & \multicolumn{2}{c}{\sub{Pancreas}} & \multicolumn{2}{c}{\sub{Kidney}} & \sub{Rare sites}
    & \multicolumn{2}{c}{\sub{All lesions}} & \multicolumn{2}{c}{}\\
    \cmidrule(lr){2-3}\cmidrule(lr){4-5}\cmidrule(lr){6-7}\cmidrule(lr){8-9}\cmidrule(lr){10-11}\cmidrule(lr){12-12}\cmidrule(lr){13-14}\cmidrule(lr){15-16}
    Model & \m{Dice} & \m{F1} & \m{Dice} & \m{F1} & \m{Dice} & \m{F1} & \m{Dice} & \m{F1} & \m{Dice} & \m{F1} & \m{Dice} & \m{Dice} & \m{F1} & \m{Dice} & \m{F1}\\
    \midrule
    \rowcolor{black!5}
    \multicolumn{16}{l}{\textit{Fixed-output lesion segmentation}}\\
    GF-Screen
    & \scorecell{6.9}{48.9} & \scorecell{8.8}{47.7} & \scorecell{9.3}{53.9} & \scorecell{11.2}{64.8} & \scorecell{47.9}{59.9} & \scorecell{33.9}{70.8} & \scorecell{53.7}{59.1} & \scorecell{61.3}{80.4} & \scorecell{29.2}{31.8} & \scorecell{14.8}{29.3} & \scorecell{4.3}{26.3} & \scorecell{10.3}{38.1} & \scorecell{4.2}{24.0} & \scorecell{23.1}{45.1}\ci{21.1}{25.2} & \scorecell{22.4}{52.8}\ci{20.2}{24.5}\\
    PASTA
    & \scorecell{35.8}{48.9} & \scorecell{43.0}{47.7} & \scorecell{46.8}{53.9} & \scoresecond{60.5}{64.8} & \scoresecond{55.8}{59.9} & \scoresecond{65.3}{70.8} & \scorecell{39.1}{59.1} & \scorecell{63.1}{80.4} & \scorecell{14.6}{31.8} & \scorecell{12.6}{29.3} & \scorecell{2.9}{26.3} & \scorecell{15.2}{38.1} & \scoresecond{10.6}{24.0} & \scorecell{30.0}{45.1}\ci{27.7}{32.3} & \scorecell{42.5}{52.8}\ci{39.2}{45.9}\\
    R-Super
    & \scorecell{0.3}{48.9} & \scorecell{0.0}{47.7} & \scorecell{0.0}{53.9} & \scorecell{0.0}{64.8} & \scorecell{55.4}{59.9} & \scorecell{41.3}{70.8} & \scorecell{51.2}{59.1} & \scorecell{61.0}{80.4} & \scoresecond{31.3}{31.8} & \scoresecond{28.1}{29.3} & \scorecell{2.1}{26.3} & \scorecell{1.1}{38.1} & \scorecell{1.8}{24.0} & \scorecell{20.2}{45.1}\ci{18.8}{21.6} & \scorecell{22.0}{52.8}\ci{20.4}{23.7}\\
    \midrule
    \rowcolor{black!5}
    \multicolumn{16}{l}{\textit{Text-promptable segmentation}}\\
    SAT-Pro
    & \scorecell{21.3}{48.9} & \scorecell{32.2}{47.7} & \scorecell{30.9}{53.9} & \scorecell{42.8}{64.8} & \scorecell{1.6}{59.9} & \scorecell{3.2}{70.8} & \scorecell{10.7}{59.1} & \scorecell{21.2}{80.4} & \scorecell{1.2}{31.8} & \scorecell{0.1}{29.3} & \scorecell{0.0}{26.3} & \scorecell{0.0}{38.1} & \scorecell{0.1}{24.0} & \scorecell{9.4}{45.1}\ci{8.0}{10.9} & \scorecell{16.6}{52.8}\ci{14.0}{19.3}\\
    UniBioMed
    & \scorecell{11.5}{48.9} & \scorecell{1.4}{47.7} & \scorecell{11.6}{53.9} & \scorecell{1.8}{64.8} & \scorecell{2.3}{59.9} & \scorecell{0.1}{70.8} & \scorecell{38.0}{59.1} & \scorecell{9.5}{80.4} & \scorecell{1.6}{31.8} & \scorecell{0.0}{29.3} & \scorecell{0.9}{26.3} & \scorecell{2.8}{38.1} & \scorecell{0.2}{24.0} & \scorecell{9.8}{45.1}\ci{8.9}{10.7} & \scorecell{2.2}{52.8}\ci{1.9}{2.5}\\
    BiomedParse v2
    & \scorecell{25.7}{48.9} & \scorecell{6.2}{47.7} & \scorecell{28.3}{53.9} & \scorecell{4.5}{64.8} & \scorecell{3.3}{59.9} & \scorecell{1.2}{70.8} & \scorebest{59.1}{59.1} & \scorecell{63.7}{80.4} & \scorecell{19.4}{31.8} & \scorecell{5.1}{29.3} & \scoresecond{10.2}{26.3} & \scorecell{17.0}{38.1} & \scorecell{3.3}{24.0} & \scorecell{23.3}{45.1}\ci{21.5}{25.1} & \scorecell{14.0}{52.8}\ci{12.6}{15.3}\\
    VoxTell
    & \scorecell{42.8}{48.9} & \scorecell{29.0}{47.7} & \scorecell{51.8}{53.9} & \scorecell{55.2}{64.8} & \scorecell{28.1}{59.9} & \scorecell{25.5}{70.8} & \scorecell{47.6}{59.1} & \scorecell{64.7}{80.4} & \scorecell{8.4}{31.8} & \scorecell{1.9}{29.3} & \scorecell{8.9}{26.3} & \scoresecond{17.4}{38.1} & \scorecell{9.5}{24.0} & \scorecell{29.3}{45.1}\ci{26.8}{31.7} & \scorecell{31.0}{52.8}\ci{28.2}{33.7}\\
    VoxTell (class)
    & \scoresecond{45.6}{48.9} & \scoresecond{43.8}{47.7} & \scorebest{53.9}{53.9} & \scorecell{57.7}{64.8} & \scorecell{45.2}{59.9} & \scorecell{57.6}{70.8} & \scorecell{49.5}{59.1} & \scoresecond{73.3}{80.4} & \scorecell{27.7}{31.8} & \scorecell{22.1}{29.3} & \scorecell{8.0}{26.3} & \scoresecond{17.4}{38.1} & \scorecell{9.5}{24.0} & \scoresecond{35.3}{45.1}\ci{32.9}{37.7} & \scoresecond{44.0}{52.8}\ci{40.9}{47.0}\\
    \midrule
    \method{}
    & \scorebest{48.9}{48.9} & \scorebest{47.7}{47.7} & \scoresecond{52.3}{53.9} & \scorebest{64.8}{64.8} & \scorebest{59.9}{59.9} & \scorebest{70.8}{70.8} & \scoresecond{58.3}{59.1} & \scorebest{80.4}{80.4} & \scorebest{31.8}{31.8} & \scorebest{29.3}{29.3} & \scorebest{26.3}{26.3} & \scorebest{38.1}{38.1} & \scorebest{24.0}{24.0} & \scorebest{45.1}{45.1}\ci{42.4}{47.6} & \scorebest{52.8}{52.8}\ci{49.9}{55.6}\\
    \bottomrule
  \end{tabular}
  \end{adjustbox}
  \caption{\textbf{Text-prompted lesion segmentation (Dice) and detection (F1) on seven held-out CT cohorts.}
  The cohorts cover lesions of common organs, six rarely annotated sites (NCI-MATCH), and fully annotated
  CTs with every lesion marked (\tumordata{}). \method{} is best on every cohort by F1 and best or second best
  by Dice. Baselines are competitive on single organs, but \method{} more than doubles the best of them at
  the rare sites and on \tumordata{}. NCI-MATCH has no F1, as it annotates only selected lesions. Brackets: 95\% CIs; best per column in \textbf{bold}, second \underline{underlined}.}
  \label{tab:main_results}
\end{table*}
\method{} learns from two sources: CT scans with lesion masks and routine CT studies with their radiology reports. Both are converted into the question--answer format of \cref{sec:formulation} (details in \suppref{sec:supp_public}).

\paragraph{Voxel-labeled datasets}
\label{sec:data_masks}
The annotated pool comprises 21,693 CT volumes from 48 sources, mostly public
lesion collections~\cite{antonelli2022msd,ds_msd_source,ds_lidc,ds_lndb,ds_structseg,%
ds_covid19_ct,ds_covid19_20,ds_covid19_lung,ds_lnq,ds_kipa22,ds_kits23,%
elbatel2026trials,ds_adrenal_acc,ds_hcc_tace,ds_rider_lung,%
ds_colorectal_liver_metastases,ds_panorama,ds_waw_tace,ds_fumpe,ds_3dircadb,%
ds_flare23,ds_pancancer_resource,bassi2025radgpt,ds_autopet,dexl2026autopet3,%
ds_autopet_longitudinal,ds_cptac_hnscc,ds_radcure,ds_mswal,li2025pants,%
ds_recist,ds_myeloma,ds_plc_cect,ds_hecktor2022,ds_instance,ds_liver_lesions,%
ds_totalseg_v2_data,ds_worc_melanoma,ds_plethora,ds_nsclc_radiomics,%
ds_effusions}, lesion-free control cohorts~\cite{ds_quadra,ds_pancreas_ct,ds_colonography,ds_chaos}, and the training cohort of \tumordata{}. \tumordata{} is an in-house oncology CT dataset of 216 patients from four US states, in which radiologists delineated co-occurring primary tumors, pathological lymph nodes, bone and visceral metastases, and other lesions as separate classes. Its training cohort comprises 139 patients from one state, and the remaining patients from other states are held out for evaluation (\cref{sec:experiments}). Since these sources define their labels differently, a short label card per source states what each label means and whether every lesion in a scan has a mask. It keeps, for instance, liver metastases and primary liver tumors apart, and it prevents false negatives from sources that label only selected lesions. Each training crop is then paired with a question, which may ask for all lesions in view (``\textit{Find all lesions in this scan.}''), for the lesions of one organ (``\textit{Examine the liver for lesions.}''), or for one specific finding (``\textit{Segment any pulmonary nodules.}''). A templated answer states whether the target is present (``\textit{There is a pulmonary nodule in this region.}''), and the mask is empty if it is not.

\paragraph{Routine CT studies}
\label{sec:data_reports}
The report corpus contains 350,000 routine CT studies of 72,027 patients with their reports (315,000 for training, 35,000 held out), acquired from 2008 onward at Providence, a health network of more than 1,000 clinics across
seven US states, distinct from the source of \tumordata{}.
We prompt GPT-5.6-sol~\cite{openai2025gpt5} to convert each report into
finding records, each with a neutral question, an answer restricted to
CT-visible morphology, and the anatomy in which the finding can be observed,
which yields 4.4M question--answer pairs. About 10\% of them describe a tumor.
Half describe healthy anatomy, and nearly a third describe benign mimics, such
as cysts and calcifications, or other non-tumor abnormalities. This provides the dense negative and contrastive language that lesion masks rarely contain. TotalSegmentator~\cite{wasserthal2023totalsegmentator} is used to locate the named
anatomy, and the training crop is centered on it. In 15\% of the cases, a crop
that misses the anatomy is paired with a non-visibility answer instead
(``\textit{The right lung is not visible in this region.}''), so the model must
ground its answer in the image rather than in report priors. The model never
sees the report itself.
\section{Experimental Setup}
\label{sec:experiments}

\begin{figure*}[t]
  \centering
  \includegraphics[width=\textwidth]{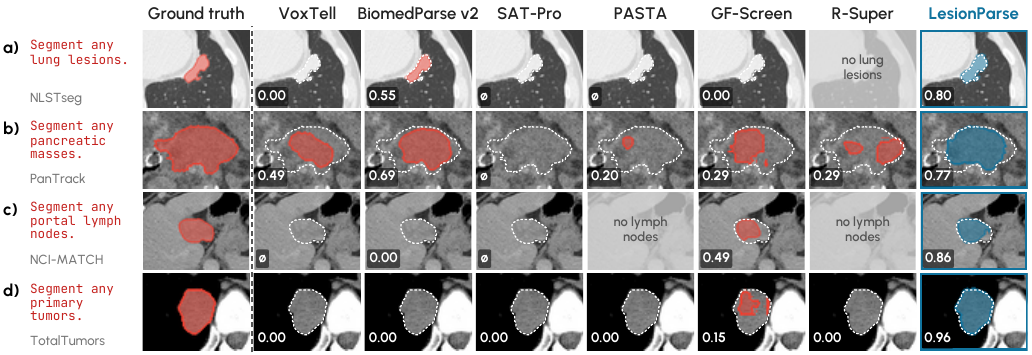}
  \caption{\textbf{Qualitative comparison with established lesion segmentation models.}
  Predictions with the ground truth outlined (Dice, $\varnothing$: empty
  prediction). Text-promptable baselines often miss the requested lesion, and
  fixed-output models return the same lesion mask for every request. R-Super
  covers only liver, pancreatic, and renal lesions, and PASTA also lung lesions
  (grey: not covered). \method{} is the only model that delineates all four,
  including a lung lesion abutting the mediastinum and a portal lymph node.}
  \label{fig:qualitative}
\end{figure*}

\paragraph{Evaluation cohorts}
We evaluate \method{} on seven held-out CT cohorts spanning the thorax, abdomen, and pelvis. All cohorts are independent of our training data, with no patient overlap, and none are included in the published training datasets of the baselines. Five cohorts focus on
a single organ: lung lesions in TumorMap-Lung~\cite{tumormap_lung} and
NLSTseg~\cite{chen2025nlstseg}, colorectal liver metastases in
WORC~\cite{worc_crlm}, pancreatic lesions in
PanTrack~\cite{kirchhoff2026exploiting}, and renal tumors and cysts in
Radboud~\cite{humpire2023kidney}. We further evaluate site-specific lesion segmentation at six rarely annotated anatomical sites in the unseen NCI-MATCH trial cohort~\cite{eay131_annotations}. For three of them, \method{} has no dedicated voxel-level training masks either. 
We also evaluate on two held-out \tumordata{} cohorts, which feature separate labels for co-occurring lesion types (\cref{sec:data}). One cohort comprises 53 patients from three other states to test generalization across regions and scanner distributions (\cref{tab:main_results} and \cref{fig:lesiontypes}, left). In the double-read cohort of 26 held-out patients, two radiologists independently delineated all lesions, so that \method{} can be compared with inter-reader agreement (\cref{fig:lesiontypes}, right). Except for NCI-MATCH, all queries request segmentation of every annotated lesion. PanTrack annotates only a subset of its liver lesions, so we score it within a dilated pancreas region (\suppref{sec:supp_cohorts}).

\paragraph{Baselines}
We compare against seven state-of-the-art models: three fixed-output lesion segmentation models,
\textbf{GF-Screen}~\cite{wu2026gfscreen}, \textbf{PASTA}~\cite{lei2025pasta}
with its organ-specific checkpoints, and \textbf{R-Super}~\cite{bassi2025rsuper},
which learns from masks and report-derived constraints, and four
text-promptable models, \textbf{SAT-Pro}~\cite{zhao2025sat},
\textbf{UniBioMed}~\cite{wu2026unibiomed}, \textbf{BiomedParse
v2}~\cite{zhao2025biomedparse,microsoft2025biomedparsev2}, and
\textbf{VoxTell}~\cite{rokuss2026voxtell}, which we prompt either with the
generic term \texttt{lesion} or with the target's class name. All baselines run
with their released weights and inference pipelines, and fixed-output models
reuse their lesion foreground for every request. We exclude interactive
models, which require spatial prompts.

\paragraph{Metrics}
We report Dice per scan, averaged within each target and then across targets
or cohorts. For detection, we follow LongiSeg~\cite{rokuss2024longitudinal}, treat connected
components as lesions, and report lesion-wise F1 per scan, averaged in the same way: a reference lesion
counts as found, and a predicted lesion as correct, if it is matched to a
counterpart with IoU $>0.1$ (\suppref{sec:supp_detection}). We omit NCI-MATCH from F1, as it annotates only
selected target lesions, so correctly found unannotated lesions would count
as false positives. All 95\% CIs bootstrap scans within each cohort, paired for model comparisons. Ablations additionally report in-distribution Dice on held-out scans from the 20\% validation splits of the training sources and average the held-out benchmark both over its seven cohorts, as in \cref{tab:main_results}, and over its 20 targets.

\paragraph{Implementation details}
Image encoder and mask decoder form a convolutional U-Net with a residual encoder~\cite{isensee2024nnunetrevisited}, initialized from VoxTell~\cite{rokuss2026voxtell}. We use
Qwen3-VL-2B-Instruct~\cite{bai2025qwen3vl} as the text decoder, adapted with rank-16
LoRA~\cite{hu2022lora}. We train on $192^3$ crops with SGD for the CNN and
AdamW for all other parameters, with a global batch of 24 on four A100 GPUs
for 500K updates (12M training crops, about twelve days). Ablations pair models that share data, seed, initialization, and schedule and differ only in the ablated factor and most train for fewer updates to bound compute. At inference, overlapping windows each answer the question and masks predicted from \texttt{[SEG]} are
fused with Gaussian weighting (\suppref{sec:supp_implementation}).
\section{Results and Discussion}
\label{sec:results}

\paragraph{A new state of the art in lesion segmentation and detection}
\method{} is the best or second-best model by Dice on every held-out cohort
and the best by lesion-wise F1 on every cohort with complete lesion
annotations (\cref{tab:main_results}). It surpasses class-prompted VoxTell,
the previous state of the art, by 9.8 mean Dice (paired 95\% CI $[7.5, 12.0]$)
and 8.8 mean F1 ($[5.9, 11.9]$), and every
fixed-output model by more than 15 Dice. Baselines are competitive only on the
organs they were built for: R-Super, which covers liver, pancreatic, and renal
lesions, ranks second on Radboud but fails on both lung cohorts, and PASTA,
with its organ-specific checkpoints, ranks second on WORC but stays below 3
Dice at the NCI-MATCH sites.
\method{}, in contrast, is strong throughout, as a single model for clinical
use must be, and outperforms class-prompted VoxTell on 17 of the 20 targets of
the seven cohorts. F1 also exposes errors that Dice hides: BiomedParse v2, the
best model on PanTrack by Dice, ranks only fourth there by F1 (63.7 versus
80.4 for \method{}), as it predicts more spurious lesions.
\Cref{fig:qualitative} shows lesions from four cohorts that the baselines miss
or capture only partially.

\begin{figure}[t]
  \centering
  \includegraphics[width=\columnwidth]{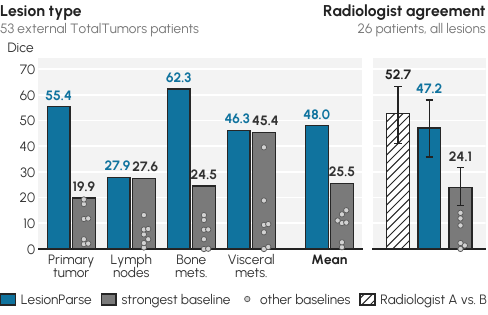}
  \caption{\textbf{Segmentation of individual lesion types and comparison with radiologists on \tumordata{} (Dice).}
  Left: \method{} leads for every lesion type, especially for the clinically
  relevant primary tumors. Right: on 26 double-read patients, it comes closest
  to the agreement between two radiologists (whiskers: 95\% CI). All models in
  \suppref{sec:supp_cohorts}.}
  \label{fig:lesiontypes}
\end{figure}
\begin{figure}[t]
  \centering
  \includegraphics[width=\columnwidth]{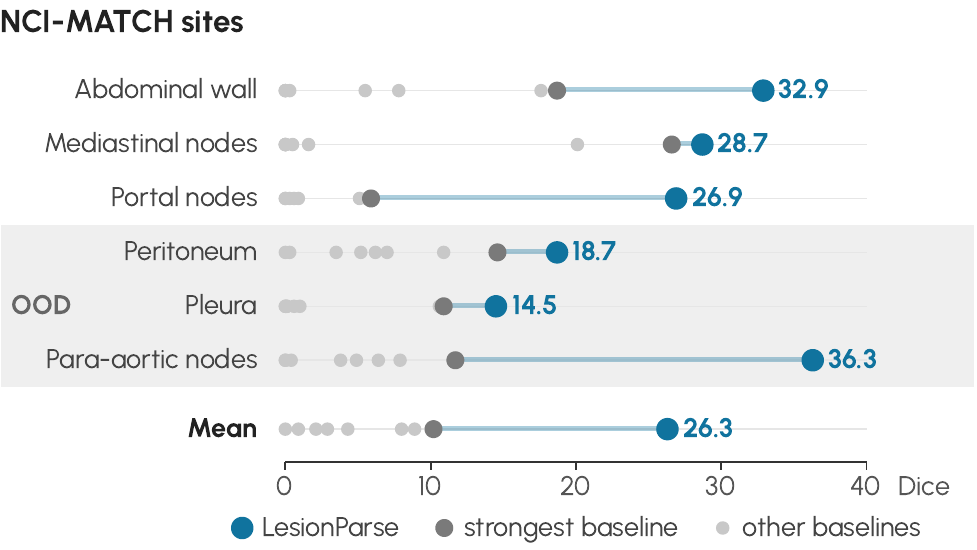}
  \caption{\textbf{Performance on six rarely annotated anatomical sites (NCI-MATCH, Dice).}
  \method{} is best at every site, including three that lack dedicated
  voxel-level training masks but are described in routine reports ({\setlength{\fboxsep}{1pt}\colorbox{gray!15}{OOD}}),
  and more than doubles the mean Dice of the strongest baseline. All models in
  \suppref{sec:supp_nci_sites}.}
  \label{fig:sites}
\end{figure}

\paragraph{\method{} singles out the queried lesion type}
\Cref{tab:main_results} scores \tumordata{} on all lesions of a scan together.
Clinical questions are often more specific, such as the extent of the primary
tumor or of the involved nodes. We therefore also query the 53 \tumordata{}
test patients, from states outside the training data and with a different
scanner mix, separately for primary tumors, pathological nodes, and bone and
visceral metastases (\cref{fig:lesiontypes}, left). Fixed-output models cannot
separate these types by construction, and the strongest text-promptable
baseline reaches 25.5 mean Dice. \method{} reaches 48.0 and leads for every
type, with 55.4 versus at most 19.9 Dice for primary tumors. These categories
appear in its training data, albeit from patients of another state, and
\method{} is, to our knowledge, the first model that reliably separates them
on request. Its lead also does not depend on this dataset: without \tumordata{}, \method{} still surpasses
class-prompted VoxTell by 7.9 mean Dice on the other six cohorts
(\suppref{sec:supp_targets}).

\paragraph{Performance approaches inter-radiologist agreement}
Lesion delineation is itself ambiguous. In 26 held-out \tumordata{} patients,
two radiologists independently delineated all lesions, and their masks agree
at only 52.7 Dice. \method{} agrees with them at 47.2 Dice on average, and its
difference to the inter-reader agreement is not significant (95\% CI
$[-15.1, 2.8]$), whereas no baseline exceeds 24.1 (\cref{fig:lesiontypes},
right).

\paragraph{\method{} leads at rarely annotated anatomical sites}
Public lesion datasets concentrate on a few organs. We query six sites that
they rarely cover, abdominal-wall, peritoneal, and pleural lesions and
mediastinal, para-aortic, and portal lymph nodes, in NCI-MATCH
(\cref{fig:sites}). \method{} is best at all six, with a mean Dice of 26.3,
more than twice that of the strongest baseline. Baselines fail most on lymph
nodes, which are central to cancer staging: on the three nodal stations, six
of the eight baselines average below 4 Dice, whereas \method{} reaches 30.6.
Peritoneal and pleural lesions and para-aortic nodes are out of distribution
even for \method{}, as none of its training datasets specifically targets
these sites. Routine reports, however, describe them often, with 185K training
question--answer pairs on the peritoneum, 138K on para-aortic and adjacent
nodes, and 16K on pleural lesions.

\begin{table}[t]
  \centering
  \small
  \setlength{\tabcolsep}{3.2pt}
  \newcommand{\gain}[1]{\textsubscript{\,\color{green!45!black}$+$#1}}
  \begin{tabular}{@{}clcccc@{}}
    \toprule
    & & Reports & & \multicolumn{2}{c}{Unseen benchmark}\\
    \cmidrule(l){5-6}
    Training & & : masks & ID & 7 cohorts & 20 targets\\
    \midrule
    & Masks only & -- & 39.2 & 31.1 & 29.3\\
    \rowcolor{gray!10}
    \multirow{-2}{*}{15\%} & + reports & 1\,:\,1 & \textbf{42.8}\gain{3.6} & \textbf{34.6}\gain{3.5} & \textbf{30.7}\gain{1.4}\\
    \addlinespace[2pt]
    & Masks only & -- & 51.5 & 38.4 & 32.9\\
    \rowcolor{gray!10}
    \multirow{-2}{*}{50\%} & + reports & 1\,:\,1 & \textbf{52.1}\gain{0.6} & \textbf{39.6}\gain{1.2} & \textbf{36.1}\gain{3.3}\\
    \addlinespace[2pt]
    & Masks only & -- & 59.9 & 40.4 & 36.4\\
    \rowcolor{gray!10}
    \multirow{-2}{*}{100\%} & + reports & 1\,:\,2 & \textbf{60.1}\gain{0.2} & \textbf{44.2}\gain{3.8} & \textbf{39.1}\gain{2.6}\\
    \bottomrule
  \end{tabular}
  \caption{\textbf{Learning from reports at three training lengths (Dice).}
  Each block pairs two models trained alike for the stated share of the full
  schedule. The second also learns from reports, as question--answer pairs
  without masks, in the stated ratio. The in-distribution (ID)
  gain fades with longer training, while the gain on the unseen benchmark
  remains. Setup in \suppref{sec:supp_report_1000}.}
  \label{tab:ablations}
\end{table}
\begin{figure}[t]
  \centering
  \includegraphics[width=\columnwidth]{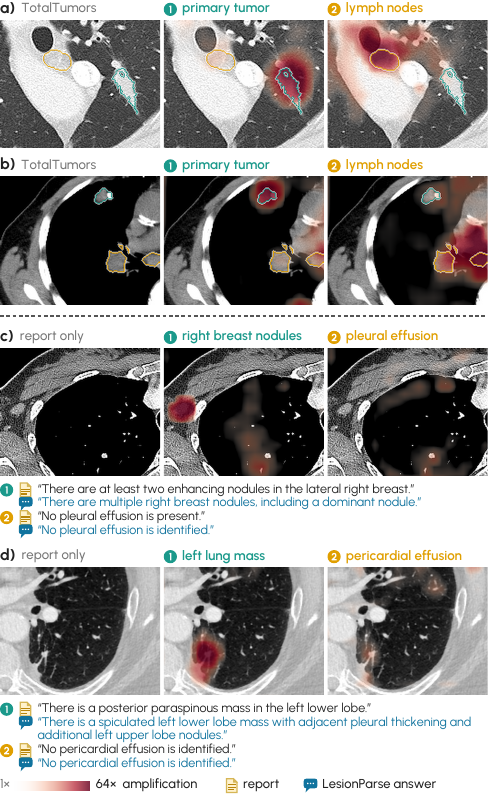}
  \caption{\textbf{Gate maps for two requests on the same crop.} Color:
  amplification of the features by the fine-scale gate $g_{24}$
  (\cref{eq:gate}). \textit{a, b)} Held-out \tumordata{} crops with two
  annotated targets: the amplification follows the requested one. \textit{c, d)}
  Held-out clinical CTs with only a report: the gate focuses on an abnormality matching the reported
  finding (1) and stays diffuse for an absent one (2).}
  \label{fig:gate_requests}
\end{figure}

\paragraph{Reports improve segmentation}
To measure what reports add, we pair models that share the annotated data,
sampling, and segmentation loss and differ only in whether they also learn
from report-derived question--answer pairs (\cref{tab:ablations}). Reports
raise test-cohort Dice by up to 3.8 points. In distribution, masks eventually suffice, and the gain shrinks from 3.6 to 0.2
points. On the unseen test cohorts, however, reports show a clear gain even at
full length ($+3.8$ per cohort, $+2.6$ per target): what \method{} learns from reports transfers to scans
unlike those it has masks for.

\paragraph{Reports act through the shared image features}
Training all four combinations of gates and reports
(\suppref{sec:supp_factorial}) shows that each improves out-of-distribution
Dice on its own ($+2.5$ and $+2.6$) and that together they add 4.0 points.
Crucially, reports improve segmentation by shaping the image features, not
merely the language model: when report answers can no longer send gradients
into the encoder and the gates, the model loses almost the entire
in-distribution report gain (2.5 of 2.6 points) and 3.1 points of answer F1.
The gates, in turn, make them specific to the question.

\begin{table}[t]
  \centering
  \small
  \setlength{\tabcolsep}{4pt}
  \newcommand{\gain}[1]{\textsubscript{\,\color{green!45!black}$+$#1}}
  \begin{tabular}{@{}lcc@{}}
    \toprule
    & Ungated & + gates\\
    \midrule
    \multicolumn{3}{@{}l}{\textit{Segmentation} (Dice)}\\
    \quad In-distribution & 23.3 & \textbf{27.2}\gain{3.9}\\
    \quad Unseen, 7 cohorts & 20.1 & \textbf{24.2}\gain{4.2}\\
    \quad Unseen, 20 targets & 20.7 & \textbf{24.9}\gain{4.2}\\
    \midrule
    \multicolumn{3}{@{}l}{\textit{Answer accuracy}}\\
    \quad RadFact F1 & 59.4 & \textbf{61.7}\gain{2.3}\\
    \quad METEOR & 50.9 & \textbf{51.8}\gain{0.9}\\
    \midrule
    \multicolumn{3}{@{}l}{\textit{Image dependence}}\\
    \quad F1 drop on an empty CT & 41.0 & \textbf{53.9}\gain{12.9}\\
    \quad Answers changed by image swap (\%) & 19.8 & \textbf{29.9}\gain{10.2}\\
    \bottomrule
  \end{tabular}
  \caption{\textbf{Effect of question gates on segmentation and answers.}
  Both models differ only in the gates and train for 15\% of the full
  schedule. Gates raise Dice by about four points in and out of distribution,
  make the answers more accurate, and tie them more closely to the image.
  Image swap: the crop is replaced by one with the opposite lesion status.
  Details in \suppref{sec:supp_gate_ablation}.}
  \label{tab:answers}
\end{table}
\paragraph{Question-conditioned gates focus on the queried lesion}
\Cref{tab:answers} compares two models, both trained with reports, that
differ only in whether the question gates the visual features. Gating improves
Dice by about four points on held-out scans of the training sources and on the
benchmark alike, with only 0.75M additional parameters.
\Cref{fig:gate_requests} illustrates the mechanism of the gates, which act
like a question-specific attention map. When one crop contains two annotated
targets, the question determines which one is highlighted: across a subset of 31 such crops, the gate amplifies features
inside a target by a median $23\times$ when it is queried, but only
$3.5$--$5.4\times$ when the other one is. Strikingly, the gates also act where
no mask exists: on clinical CTs with only a report, the gate focuses on an
abnormality matching the reported finding and stays diffuse when it is absent
(\cref{fig:gate_requests}c,d; \suppref{sec:supp_more_qualitative}), although
no voxel of these scans was ever annotated.

\paragraph{Answers follow the scan, not language priors}
The mask decoder is conditioned on the \texttt{[SEG]} token, which follows the
answer tokens, so each mask depends on the answer, and the answers must
themselves be grounded in the image. We test this on 3,132 report-derived
questions about 250 held-out CT studies. \method{} reaches a
RadFact~\cite{bannur2024maira2} F1 of 67.1 against the reports, judged by an
LLM for clinical equivalence (\suppref{sec:supp_vqa}), but only 7.7 when the
CT is replaced by an empty volume. Gates make the answers both more accurate
and more dependent on the image (\cref{tab:answers}): they raise RadFact F1
from 59.4 to 61.7, an empty CT then removes 53.9 instead of 41.0 points of
agreement, and when an annotated crop is swapped for one with the opposite
lesion status, 29.9\% instead of 19.8\% of the lesion-presence answers change.

\paragraph{Limitations and future work}
\method{} is so far limited to CT, on which most lesions are imaged in
clinical practice, but as its question interface does not depend on the
modality, extending it to MRI and PET is a natural next step. At rarely
annotated sites, absolute Dice remains low for all models
(\suppref{sec:supp_nci_sites}). As reports describe such findings far more
often than masks do, larger report corpora offer a direct path forward.
Reports also describe how lesions change between examinations, which
\method{} does not yet use. Pairing them with prior scans could extend it to
longitudinal assessment~\cite{rokuss2024longitudinal}.
Since it is queried in plain language and answers with text and a mask,
\method{} could also serve as a tool for agentic systems that interpret and
track findings across examinations~\cite{rokuss2026lesionagent,isensee2026nninteractiveagent,roschewitz2026radagent}.
\section{Conclusion}
\label{sec:conclusion}
We introduce \method{}, which learns 3D lesion segmentation from voxel
masks and routine radiology reports by first answering a question about the
scan. Question-conditioned gates share one image representation between
answer and mask, so that language shapes the features used for delineation.
\method{} sets a new state of the art across seven CT cohorts, singles out
requested sites and lesion types, and improves from radiology reports. As reports
are already written in routine care, this opens a scalable path
toward segmentation models that understand what they segment.

\label{page:main-end}

\section*{LLM Usage Statement}
GPT-5.6-sol~\cite{openai2025gpt5} converted the free-text radiology reports
into structured finding records (\cref{sec:data_reports}) and served as the
RadFact judge in the answer evaluation. Claude Opus 5.5 was used for
writing assistance. The authors take full responsibility for the content of
this paper.

{\small
    \bibliographystyle{ieeenat_fullname}
    \bibliography{
        references,
        dataset_references,
        related_references
    }
}

\maketitlesupplementary
\setcounter{section}{0}
\setcounter{figure}{0}
\setcounter{table}{0}
\setcounter{equation}{0}
\renewcommand{\thesection}{\Alph{section}}
\renewcommand{\thefigure}{S\arabic{figure}}
\renewcommand{\thetable}{S\arabic{table}}
\renewcommand{\theequation}{S\arabic{equation}}
\renewcommand{\theHsection}{S\Alph{section}}
\renewcommand{\theHfigure}{S\arabic{figure}}
\renewcommand{\theHtable}{S\arabic{table}}
\renewcommand{\theHequation}{S\arabic{equation}}
\noindent This supplement details the architecture and training of \method{}
(\cref{sec:supp_implementation}), the construction of mask- and
report-derived questions (\cref{sec:supp_public}), the \tumordata{} cohorts
(\cref{sec:supp_institutional}), the evaluation protocol with additional
results (\cref{sec:supp_evaluation}), additional qualitative results
(\cref{sec:supp_more_qualitative}), the controlled experiments
(\cref{sec:supp_gate_ablation}), the quality and image dependence of the generated answers
(\cref{sec:supp_vqa}), the public data sources (\cref{sec:supp_sources}), and the report
extraction prompt (\cref{sec:supp_prompts}).

\section{Implementation Details}
\label{sec:supp_implementation}

\subsection{Architecture}
\method{} couples a 3D image encoder and mask decoder with the text decoder of
Qwen3-VL-2B-Instruct~\cite{bai2025qwen3vl} through question gates and two
adapters (\cref{tab:implementation}). The input is a single-channel $192^3$ CT
crop at native voxel spacing with per-volume z-score normalization. The
language model runs without its vision tower. Its base weights stay frozen and
are adapted with LoRA~\cite{hu2022lora} (rank 16, $\alpha=32$, dropout 0.05)
on all attention and MLP projections. The visual adapter brings the gated maps
to a common $12^3$ grid (space-to-depth for $\tilde F_{24}$, upsampling for
$\tilde F_6$), average-pools them to $8^3=512$ positions, and projects each
position to a 2,048-d token with a two-layer MLP. The tokens carry 3D rotary
positions (the multimodal RoPE of Qwen3-VL). The SEG adapter, a residual MLP,
maps $h_{\mathrm{SEG}}$ to the query projections that condition each decoder
stage. Qwen3-VL-2B ties its input embeddings to its output head. We
add the \texttt{[SEG]} token as in LISA~\cite{lai2024lisa} and train this
shared vocabulary matrix through the output head, which also adapts the output
distribution to radiology answers.

\subsection{Question gate}
\label{sec:supp_gates}
The question-only pass runs the language model on $q$ without image tokens or
answer and returns the final-layer state $h_q$
of the last question token. At each scale $s\in\{24,12,6\}$, the attention in
\cref{eq:gate} of the main paper compares $h_q$ with the embedding
$F_s(v)$ at every grid position $v$:
\begin{gather}
  \mathrm{Attn}_s(h_q,F_s)(v)
  =\frac{\exp\bigl(q^\top k_s(v)/\sqrt d\bigr)}
        {\sum_{w}\exp\bigl(q^\top k_s(w)/\sqrt d\bigr)},
  \label{eq:supp_gate}\\
  q=W_Q\,\bar h_q,\qquad k_s(v)=W_s\,\bar F_s(v)+W_{\mathrm{pos}}\,p(v),\notag
\end{gather}
with query $q$, key $k_s(v)$, and $d=256$. The bar denotes layer normalization without learned parameters,
and $p(v)\in[-1,1]^3$ is the position of $v$ within the crop. $W_Q$ and
$W_{\mathrm{pos}}$ are shared across scales, and $W_{\mathrm{pos}}$ starts at
zero, so the gate is initially driven by content alone. The resulting weight
scales all channels of $F_s(v)$ alike. As the softmax runs over the whole
grid, the gate shifts emphasis within the crop but cannot express that a target
is absent, which the answer states instead.

\subsection{Training}
\paragraph{Optimization}
The encoder and decoder are initialized from VoxTell~\cite{rokuss2026voxtell}
and trained with SGD (learning rate $10^{-3}$, Nesterov momentum 0.99, weight decay
$3\times10^{-5}$, polynomial decay with exponent 0.9, gradient clipping at 12).
The gates, both adapters, the query projections, LoRA, and the vocabulary are
trained with AdamW (learning rate $10^{-4}$, weight decay 0.01, 7,500-update
linear warm-up followed by cosine decay, clipping at 1). The gates and adapters
start from random weights, apart from the zero-initialized $W_{\mathrm{pos}}$.
We train with BF16 autocast and a global batch of 24 on four A100 GPUs for
500K updates (12M crops), which takes about twelve days, or about 1,200 A100
hours.

\begin{table}[t]
  \centering
  \small
  \setlength{\tabcolsep}{3pt}
  \begin{tabularx}{\columnwidth}{lYr}
    \toprule
    Component & Configuration & Params\\
    \midrule
    Image encoder & Residual 3D CNN, six stages & 90.3M\\
    Question gates & One head, $d=256$, at $24^3$, $12^3$, $6^3$ & 0.75M\\
    Visual adapter & Gated maps to 512 tokens & 13.9M\\
    Language model & Qwen3-VL-2B text decoder, frozen & --\\
    \quad LoRA & Rank 16, all projections & 17.4M\\
    \quad Vocabulary & Tied, with \texttt{[SEG]} & 311.2M\\
    SEG adapter & Residual MLP & 12.6M\\
    Mask decoder & U-Net decoder, query projections & 83.6M\\
    \midrule
    Total & & 529.7M\\
    \bottomrule
  \end{tabularx}
  \caption{\textbf{Components of \method{}} and their trainable parameters.}
  \label{tab:implementation}
\end{table}

\paragraph{Losses and source balance}
$\mathcal L_{\mathrm{mask}}$ sums binary cross-entropy and soft Dice with deep
supervision at four decoder resolutions, from $192^3$ to $24^3$ with weights
$(8,4,2,1)/15$, and applies to every example with a mask target, including empty masks.
$\mathcal L_{\mathrm{QA}}$ is the mean cross-entropy over the response tokens:
the answer, \texttt{[SEG]} for examples with a mask target, and the end of sequence, so
report answers end without \texttt{[SEG]}. Each example comes from a report
with probability 0.7. The QA term sums both sources,
$\lambda\mathcal L_{\mathrm{QA}}=\lambda_{\mathrm{ann}}\mathcal L_{\mathrm{QA}}^{\mathrm{ann}}+\lambda_{\mathrm{rep}}\mathcal L_{\mathrm{QA}}^{\mathrm{rep}}$,
where each term averages over the response tokens of one source and each
weight is half the share of that source in the batch (on average
$\lambda_{\mathrm{ann}}=0.15$ and $\lambda_{\mathrm{rep}}=0.35$). Each source
thus contributes in proportion to its examples from the first update on. QA
gradients of both sources update the encoder, gates, visual adapter, LoRA, and
vocabulary, whereas the decoder and SEG adapter receive mask gradients only.

\subsection{Inference}
Volumes are processed with $192^3$ sliding windows at half-window stride and
Gaussian weighting ($\sigma=1/8$ of the window), without test-time mirroring.
In each window, \method{} greedily generates up to 48 tokens. If it emits
\texttt{[SEG]}, its hidden state decodes the window's mask, and otherwise the
window contributes a neutral prediction. No reference answer, report, or
ground-truth crop is used.
\section{Question and Answer Construction}
\label{sec:supp_public}

\begin{figure}[t]
  \centering
  \includegraphics[width=\columnwidth]{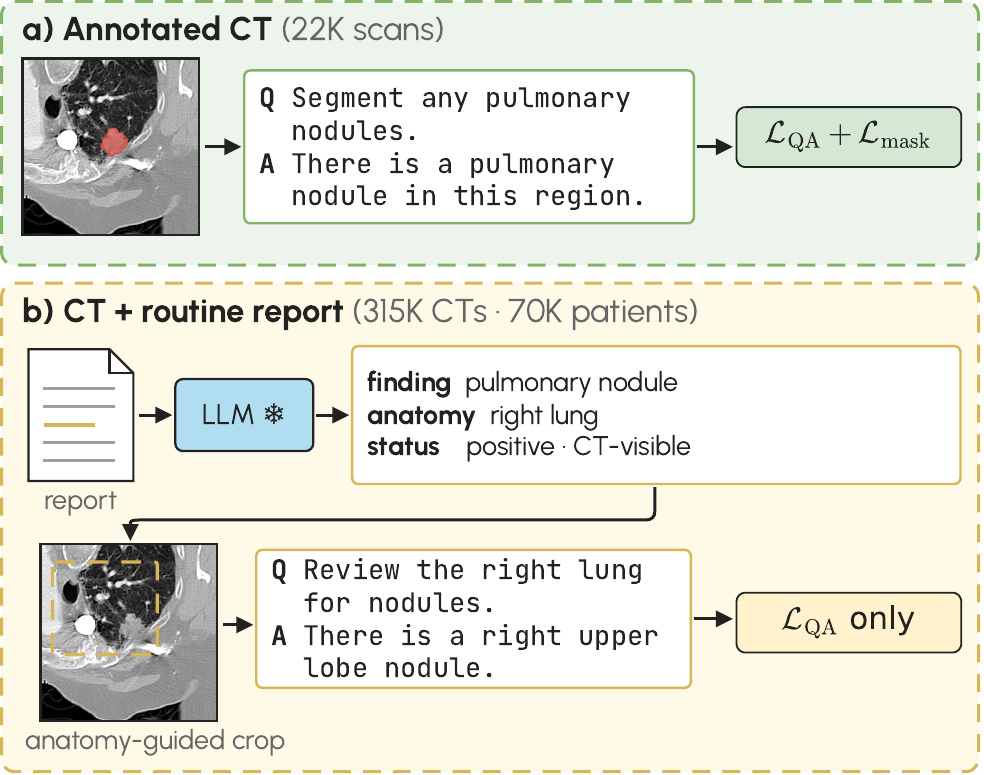}
  \caption{\textbf{Two sources of supervision, one interface.}
  \textit{a)} Annotated volumes yield templated questions and answers with a
  positive, empty, or no mask. \textit{b)} A text-only LLM turns reports into
  finding records whose anatomy selects the crop, and the resulting question
  and answer supervise language only.}
  \label{fig:data}
\end{figure}

Both sources are converted into the same question--answer format
(\cref{fig:data}). Annotated CT yields templated questions with a mask
(\cref{sec:supp_mask_questions,sec:supp_negatives}), and reports yield
free-text questions without one (\cref{sec:supp_reports}).

\subsection{Questions from annotated masks}
\label{sec:supp_mask_questions}
Each annotated source has a label card that maps its native labels to
findings, organs, synonyms, and permitted label unions, and records which
findings it annotates exhaustively. Source masks are therefore never merged
into a single ``cancer'' class. KiTS23, for example, separates kidney tumors
and cysts, so a cyst request selects cyst voxels, while a kidney-lesion
request may select their declared union. The CT, lesion labels, and TotalSegmentator anatomy
maps~\cite{wasserthal2023totalsegmentator} are cropped and augmented jointly,
and one question is sampled per crop from the \emph{augmented} labels, so the
question, answer, and mask always describe the visible content. Only the CT
and the question enter the model. Each question belongs to one of four request families,
drawn with equal probability among those the label card permits
(\cref{tab:public_routes}). Finding-directed requests name a source class,
organ-directed requests ask about an organ, region-wide requests ask for
tumors anywhere in the crop, and organ-scoped requests restrict this sweep to
a named organ or region. Answers are rendered from the cropped labels and use the same sampled finding
name as the question. For finding- and organ-directed requests, connected
components (26-connectivity, ignoring fragments below 10 voxels) decide
between a single and multiple lesions, without exact counts or sizes.
\texttt{[SEG]} is a response token only when mask supervision is available.

\begin{table*}[t]
  \centering
  \small
  \setlength{\tabcolsep}{4pt}
  \newcommand{\qa}[2]{\begin{tabular}[t]{@{}l@{}}\textit{#1}\\
    $\rightarrow$~\textit{#2}\end{tabular}}
  \begin{tabularx}{\textwidth}{llY}
    \toprule
    Request family & Example question and answer & Target mask\\
    \midrule
    Finding-directed & \qa{Segment any pulmonary nodules.}
      {There are multiple pulmonary nodules in this region.} &
      Exactly the requested class or declared union of classes\\
    \addlinespace
    Organ-directed & \qa{Assess the liver.}{The liver shows a lesion.} &
      The source's lesion labels in that organ, not the organ mask\\
    \addlinespace
    Region-wide & \qa{Find all tumor lesions in this scan.}
      {Tumor lesions are present in this region.} &
      Union of the source's tumor, mass, metastasis, node, nodule, and
      generic lesion labels\\
    \addlinespace
    Organ-scoped & \qa{Segment any lesions in the pancreas.}
      {No lesions in the pancreas.} &
      The same union, restricted to the labels of the named organ or region\\
    \bottomrule
  \end{tabularx}
  \caption{\textbf{Mask-derived questions.} Each family has three or four
  templates (14 in total). Finding- and organ-directed answers distinguish
  one from multiple lesions, and region-wide and organ-scoped answers state
  presence or absence.}
  \label{tab:public_routes}
\end{table*}

\subsection{Negatives and source balance}
\label{sec:supp_negatives}
An empty annotated mask is a supervised negative, whereas a crop without the
requested organ and every report-derived example supervise only the answer
(\cref{tab:supp_supervision}). Negative answers are scoped to what the source
annotates. A source that labels every pathology of an organ may answer that
the organ appears healthy, whereas a liver-tumor source may only state that
the liver shows no tumor. Sources that annotate only selected lesions (RECIST,
CPTAC-HNSCC) never yield negatives, and crops without their lesions are
resampled. Four lesion-free control cohorts, such as polyp-free CT
colonography for the abdomen and pelvis, add negatives without any lesion. Sources differ in size by more than two orders of magnitude. Following the
inverse square-root sampling of MultiTalent~\cite{ulrich2023multitalent}, a
source with $N_s$ training entries and sampling multiplier $m_s$ receives a
total sampling mass proportional to $m_s/\sqrt{N_s}$, so small sources are not drowned out by large ones.

\begin{table}[t]
  \centering
  \small
  \setlength{\tabcolsep}{3pt}
  \begin{tabularx}{\columnwidth}{Yll}
    \toprule
    Training example & Mask loss & Response\\
    \midrule
    Annotated target present & Positive & A + SEG + EOS\\
    Annotated target absent & Empty & A + SEG + EOS\\
    Requested organ outside the crop & None & A + EOS\\
    Report-derived question & None & A + EOS\\
    \bottomrule
  \end{tabularx}
  \caption{\textbf{Supervision per example type.} A: answer, SEG:
  \texttt{[SEG]}, EOS: end of the response. Report-derived questions include
  negatives and benign mimics.}
  \label{tab:supp_supervision}
\end{table}
\subsection{Questions from reports}
\label{sec:supp_reports}
GPT-5.6-sol~\cite{openai2025gpt5} reads each report (text only) together with
static instructions (\cref{sec:supp_prompts}), a 38-region anatomical ontology,
the 117 TotalSegmentator anatomy labels allowed as anchors, and a structured
output schema, and returns all CT-localizable findings as records. Each record
contains a neutral question, its answer, the finding family, the anatomy needed
to observe it, anatomical anchors, a CT-visibility flag, an alternative
non-visibility answer, and a finding status (\cref{tab:report_inventory}).
Anchors are direct when the finding lies in a labeled structure, such as an L2
metastasis in the L2 vertebra, and proxy when it lies in tissue without its
own TotalSegmentator label, which its neighbors then localize, such as perisigmoid nodularity
by the colon, urinary bladder, and small bowel. We designed the instructions,
ontology, and schema with feedback from radiologists. Deterministic post-processing validates anatomy names, normalizes wording, and
removes measurements, PET uptake, procedure and history details, and interval
comparisons from the answers, which must describe what is visible in the current CT.
Mimics such as cysts or calcifications are present findings with their own
answers, so the model learns to distinguish them from tumors. Of the
350,000 reports, 315,000 are used for training and 35,000 for validation. For each record, the sampler selects a linked CT volume and centers the
$192^3$ crop on the TotalSegmentator bounding boxes of the record's anchors,
with random jitter. With probability 0.15, it instead samples a crop that
excludes the anchors and replaces the answer with the record's non-visibility
answer. Answers that state a surgical absence are kept, as they hold
regardless of the crop.

\begin{table}[t]
  \centering
  \small
  \setlength{\tabcolsep}{3pt}
  \begin{tabularx}{\columnwidth}{lYr}
    \toprule
    Status & Meaning & Share\\
    \midrule
    Healthy negative & Normal anatomy or absence of a finding
      (``The lungs are clear'') & 51.2\%\\
    Non-tumor abnormality & Pathology unrelated to tumors, \eg fractures or
      degenerative change & 16.9\%\\
    Benign mimic & Lesion-like benign finding, \eg cysts, stones, or
      calcifications & 14.2\%\\
    Positive target & Tumor or suspicious lesion: mass, nodule, metastasis,
      or suspicious node & 9.4\%\\
    Not visible / limited & Anatomy not covered or not assessable on CT & 4.8\%\\
    Uncertain & Indeterminate whether the finding is tumor-related & 3.5\%\\
    \bottomrule
  \end{tabularx}
  \caption{\textbf{Report-derived question--answer records} by status
  (4,376,304 in total).
  Healthy anatomy, benign mimics, and non-tumor abnormalities dominate,
  supplying the negative and contrastive language that lesion masks lack.}
  \label{tab:report_inventory}
\end{table}
\section{\tumordata{}}
\label{sec:supp_institutional}

\subsection{Cohorts and annotations}
\tumordata{} is an in-house oncology dataset that we use for evaluation and,
with its training cohort, for training. It contains 217 oncologic CT series
from 216 patients in four US states (one training patient contributes two
series). Practicing radiologists annotated all masks in 3D on
contrast-enhanced CT, by default in the portal venous phase (an arterial or
delayed series when a lesion was better visible there), and delineated only
the clearly visible part of lesions with ambiguous borders. A category mask
covers all lesions of that category in a scan. The categories are primary
tumors, pathological lymph nodes, bone metastases, visceral metastases, and
other clinically relevant lesions. All five categories contribute to the
all-lesion union, and the first four are evaluated as category requests.

\subsection{Cohort definition}
The 53-patient external test cohort comes from three states outside the
training region and differs in scanner vendor composition. The 24-patient
internal test cohort is held out from the training region, and the remaining
patients form the training cohort. Two radiologists independently annotated
26 test patients, with a mutual all-lesion Dice of 52.7
(\cref{fig:lesiontypes}, right, of the main paper).

\subsection{Ethics and data protection}
\label{sec:supp_ethics}
All private data were collected retrospectively and de-identified before use. The use of the clinical CT--report pairs was approved by an institutional review board, which waived informed consent for this retrospective analysis. \tumordata{} was licensed in de-identified form from a commercial data provider. It is subject to institutional data-use restrictions and cannot be
publicly released. The code and model of \method{} are publicly available. Reports were processed by GPT-5.6-sol through a HIPAA-compliant Azure OpenAI deployment.
\section{Evaluation Protocols and Complete Results}
\label{sec:supp_evaluation}

\subsection{Benchmark cohorts}
\label{sec:supp_cohorts}
\Cref{tab:supp_benchmark_scope} lists the evaluated scans and requested
classes of the seven cohorts. None of these patients is part of our training data.

\paragraph{Lung, liver, and kidney}
TumorMap-Lung~\cite{tumormap_lung} contributes 67 scans with primary and
metastatic lung lesions, NLSTseg~\cite{chen2025nlstseg} 100 scans, 95 with a
primary lung cancer and 32 with nodules. Both cohorts request each lesion type and
their union, and \cref{tab:main_results} of the main paper reports the union. WORC
contributes 77 scans with colorectal liver metastases~\cite{worc_crlm},
and Radboud all 138 scans with an annotated renal abnormality, scored on that
label~\cite{humpire2023kidney}.

\begin{table}[t]
  \centering
  \small
  \setlength{\tabcolsep}{4pt}
  \begin{tabularx}{\columnwidth}{lrY}
    \toprule
    Cohort & Scans & Requested classes\\
    \midrule
    TumorMap-Lung~\cite{tumormap_lung} & 67 & Primary and metastatic lung tumors, their union\\
    NLSTseg~\cite{chen2025nlstseg} & 100 & Primary lung cancers and nodules, their union\\
    WORC~\cite{worc_crlm} & 77 & Colorectal liver metastases\\
    PanTrack~\cite{kirchhoff2026exploiting} & 52 & Pancreatic masses\\
    Radboud~\cite{humpire2023kidney} & 138 & Kidney lesions\\
    \tumordata{} (ext.) & 53 & All lesions; primary tumors, pathological lymph nodes, bone and visceral metastases\\
    NCI-MATCH~\cite{eay131_annotations} & 59 & Abdominal-wall, peritoneal, and pleural lesions; mediastinal, para-aortic, and portal lymph nodes\\
    \midrule
    Total & 546 & \\
    \bottomrule
  \end{tabularx}
  \caption{\textbf{Benchmark cohorts.} \method{} receives requests of the
  form ``\textit{Segment any \{class\}.}''}
  \label{tab:supp_benchmark_scope}
\end{table}

\paragraph{PanTrack}
PanTrack contributes 52 scans from a longitudinal pancreatic-lesion
resource~\cite{kirchhoff2026exploiting}.
Its pancreatic cancers are annotated consistently and completely, but many
scans also contain liver lesions that are annotated only in part. A model that
segments every lesion regardless of type would thus be penalized for the
unannotated ones, so, for a fair comparison, we score all models within the
pancreas region: the TotalSegmentator~\cite{wasserthal2023totalsegmentator}
pancreas mask joined with the annotated lesion and dilated by 20\,mm, applied
to prediction and ground truth alike.

\paragraph{NCI-MATCH}
NCI-MATCH/EAY131~\cite{eay131_annotations} annotates RECIST-selected target
lesions. Some annotations of this resource are evidently wrong (a mask on a
different organ or a clearly misplaced mask), so for each of the six sites we use ten cases whose ground-truth annotations we visually
verified before running any model. The 60 requests cover 59 scans, and the six sites are weighted
equally.

\paragraph{\tumordata{}}
\cref{tab:main_results} of the main paper scores the union of all five
categories on the 53 patients of the external test cohort, and the category
requests of \cref{fig:lesiontypes} of the main paper are posed on the same 53 patients
(\cref{tab:totaltumors_categories,sec:supp_institutional}).

\begin{table}[h]
  \centering
  \small
  \setlength{\tabcolsep}{4pt}
  \begin{tabular}{lccccc}
    \toprule
    Model & \shortstack{Prim.\\tumor} & \shortstack{Path.\\nodes}
    & \shortstack{Bone\\mets.} & \shortstack{Visc.\\mets.}
    & Mean\\
    \midrule
    GF-Screen & 11.7 & 5.7 & 13.2 & 9.7 & 10.1\\
    PASTA & \underline{19.9} & 7.6 & 7.5 & 9.4 & 11.1\\
    R-Super & 1.9 & 3.8 & 3.8 & 0.8 & 2.6\\
    \midrule
    SAT-Pro & 3.8 & 13.2 & \underline{24.5} & 18.9 & 15.1\\
    UniBioMed & 2.1 & 0.6 & 0.0 & 0.0 & 0.7\\
    BiomedParse v2 & 11.9 & 2.3 & 0.1 & 39.6 & 13.5\\
    VoxTell & 19.3 & 7.8 & 7.6 & 6.5 & 10.3\\
    VoxTell (class) & 17.5 & \underline{27.6} & 11.3 & \underline{45.4} & \underline{25.5}\\
    \midrule
    \method{} & \textbf{55.4} & \textbf{27.9} & \textbf{62.3} & \textbf{46.3} & \textbf{48.0}\\
    \bottomrule
  \end{tabular}
  \caption{\textbf{Requested-category segmentation on \tumordata{} (Dice)}
  on the external cohort (\cref{fig:lesiontypes} of the main paper). Best in \textbf{bold}, second best \underline{underlined}.}
  \label{tab:totaltumors_categories}
\end{table}

\subsection{Lesion-wise detection}
\label{sec:supp_detection}
Lesion-wise F1 follows LongiSeg~\cite{rokuss2024longitudinal,kirchhoff2026exploiting}
and uses the same masks and scoring region as Dice. Each connected component
of at least 3\,mm$^3$ is one lesion. For recall, each reference lesion is
greedily matched one-to-one to a predicted lesion by IoU, and for precision
vice versa. A match with IoU $>0.1$ counts the reference lesion as found or
the predicted lesion as correct. F1, the harmonic mean of recall and
precision, is averaged per scan, cohort, and over cohorts as Dice. NCI-MATCH is omitted, as its RECIST target annotations leave out
non-target lesions. Intervals resample scans within each cohort (5,000
draws), with the same draws for both models of a paired comparison.

\subsection{Baseline inference}
\label{sec:supp_text_baselines}
All baselines run with their released weights and inference code. The four
text-promptable models receive the same fixed phrase for each requested class,
and VoxTell is additionally prompted with the generic term \texttt{lesion}. A
union request, such as all lesions, is posed as a single prompt rather than
combined from the masks of separately prompted classes. UniBioMed and
BiomedParse v2 segment each axial slice with a CT window matched to the target
region, and we stack the slice masks into a volume. The fixed-output
models~\cite{wu2026gfscreen,bassi2025rsuper,lei2025pasta} return the same
foreground for every request. PASTA uses the organ checkpoint of each cohort
and the union of its four checkpoints on \tumordata{} and NCI-MATCH. R-Super
unions its three lesion channels, each restricted to its predicted organ.

\subsection{NCI-MATCH sites}
\label{sec:supp_nci_sites}
\Cref{tab:nci_sites} breaks the NCI-MATCH column of \cref{tab:main_results} of
the main paper down by site. \method{} is best on every site, including the
peritoneal, pleural, and para-aortic targets that are out of distribution even
for \method{}. Sites that public datasets rarely annotate remain challenging
for all models.

\begin{table}[t]
  \centering
  \footnotesize
  \setlength{\tabcolsep}{2.4pt}
  \renewcommand{\arraystretch}{1.1}
  \begin{tabular}{l|ccc|ccc|c}
    \toprule
    & \multicolumn{3}{c|}{Lesions} & \multicolumn{3}{c|}{Lymph nodes} & \\
    Model & \shortstack{Abd.\\wall} & \cellcolor{gray!15}\shortstack{Perito-\\neum} & \cellcolor{gray!15}\shortstack{\\Pleura}
    & \shortstack{Medi-\\astinal} & \cellcolor{gray!15}\shortstack{Para-\\aortic} & \shortstack{\\Portal} & \shortstack{\\Mean}\\
    \midrule
    GF-Screen & \scorecell{7.8}{32.9} & \scorecell{6.2}{18.7} & \scorecell{0.1}{14.5} & \scorecell{0.0}{28.7} & \scorecell{6.4}{36.3} & \scorecell{5.1}{26.9} & \scorecell{4.3}{26.3}\\
    PASTA & \scorecell{0.0}{32.9} & \scorecell{10.9}{18.7} & \scorecell{0.6}{14.5} & \scorecell{0.0}{28.7} & \scorecell{4.9}{36.3} & \scorecell{0.9}{26.9} & \scorecell{2.9}{26.3}\\
    R-Super & \scorecell{0.0}{32.9} & \scorecell{7.0}{18.7} & \scorecell{0.0}{14.5} & \scorecell{0.0}{28.7} & \scorecell{0.0}{36.3} & \scorecell{5.6}{26.9} & \scorecell{2.1}{26.3}\\
    \midrule
    SAT-Pro & \scorecell{0.0}{32.9} & \scorecell{0.0}{18.7} & \scorecell{0.0}{14.5} & \scorecell{0.0}{28.7} & \scorecell{0.0}{36.3} & \scorecell{0.0}{26.9} & \scorecell{0.0}{26.3}\\
    UniBioMed & \scorecell{0.3}{32.9} & \scorecell{3.5}{18.7} & \scorecell{0.1}{14.5} & \scorecell{0.5}{28.7} & \scorecell{0.4}{36.3} & \scorecell{0.6}{26.9} & \scorecell{0.9}{26.3}\\
    BiomedParse v2 & \scorecell{5.5}{32.9} & \scorecell{0.3}{18.7} & \scoresecond{10.9}{14.5} & \scoresecond{26.6}{28.7} & \scoresecond{11.7}{36.3} & \scoresecond{5.9}{26.9} & \scoresecond{10.2}{26.3}\\
    VoxTell & \scoresecond{18.7}{32.9} & \scoresecond{14.6}{18.7} & \scorecell{10.6}{14.5} & \scorecell{1.6}{28.7} & \scorecell{7.9}{36.3} & \scorecell{0.3}{26.9} & \scorecell{8.9}{26.3}\\
    VoxTell (class) & \scorecell{17.6}{32.9} & \scorecell{5.2}{18.7} & \scorecell{1.0}{14.5} & \scorecell{20.1}{28.7} & \scorecell{3.8}{36.3} & \scorecell{0.0}{26.9} & \scorecell{8.0}{26.3}\\
    \midrule
    \method{} & \scorebest{32.9}{32.9} & \scorebest{18.7}{18.7} & \scorebest{14.5}{14.5} & \scorebest{28.7}{28.7} & \scorebest{36.3}{36.3} & \scorebest{26.9}{26.9} & \scorebest{26.3}{26.3}\\
    \bottomrule
  \end{tabular}
  \caption{\textbf{Site-specific requests on NCI-MATCH} (Dice, ten scans per
  site). \method{} is best on all six sites, including the three that are out
  of distribution even for \method{} ({\setlength{\fboxsep}{1pt}\colorbox{gray!15}{grey}}).}
  \label{tab:nci_sites}
\end{table}

\subsection{Constituent targets and \tumordata{} cohorts}
\label{sec:supp_targets}
The seven cohorts comprise 20 targets, one per requested class in
\cref{tab:supp_benchmark_scope}. Averaged over these targets, \method{} reaches
39.1 Dice, versus 27.4 for class-prompted VoxTell, the strongest baseline, and
it leads on 17 of the 20. Its lead does not depend on \tumordata{}: on the six
other cohorts, its 9.8-Dice margin over class-prompted VoxTell in
\cref{tab:main_results} of the main paper is still 7.9 (paired 95\% CI
$[5.6, 10.3]$). Over PASTA, the strongest fixed-output model, the margin on all
seven cohorts is 15.1 ($[12.5, 17.6]$). \Cref{tab:totaltumors_benchmark} splits
\tumordata{} into its two test cohorts, and \method{} is best on both, on
patients from the training region as well as from other states.

\begin{table}[t]
  \centering
  \small
  \setlength{\tabcolsep}{4pt}
  \begin{tabularx}{\columnwidth}{Yrrr}
    \toprule
    Model & \shortstack{Same-region\\$n=24$}
      & \shortstack{External\\$n=53$} & \shortstack{Combined\\$n=77$}\\
    \midrule
    GF-Screen & 11.3 & 10.3 & 10.6\\
    PASTA & 4.8 & 15.2 & 12.0\\
    R-Super & 1.2 & 1.1 & 1.2\\
    SAT-Pro & 0.0 & 0.0 & 0.0\\
    UniBioMed & 2.6 & 2.8 & 2.7\\
    BiomedParse v2 & 26.2 & 17.0 & 19.9\\
    VoxTell & 15.7 & 17.4 & 16.9\\
    \method{} & \textbf{47.7} & \textbf{38.1} & \textbf{41.1}\\
    \bottomrule
  \end{tabularx}
  \caption{\textbf{\tumordata{} all-lesion Dice per test cohort.} The
  external cohort comes from a different geographic region than the training
  data. VoxTell receives \texttt{lesion} under both prompting schemes.
  \method{} is best on both cohorts and more than doubles every baseline on
  the external one. Best in \textbf{bold}.}
  \label{tab:totaltumors_benchmark}
\end{table}
\section{Additional Qualitative Results}
\label{sec:supp_more_qualitative}
\begin{figure*}[p]
  \centering
  \includegraphics[width=\textwidth]{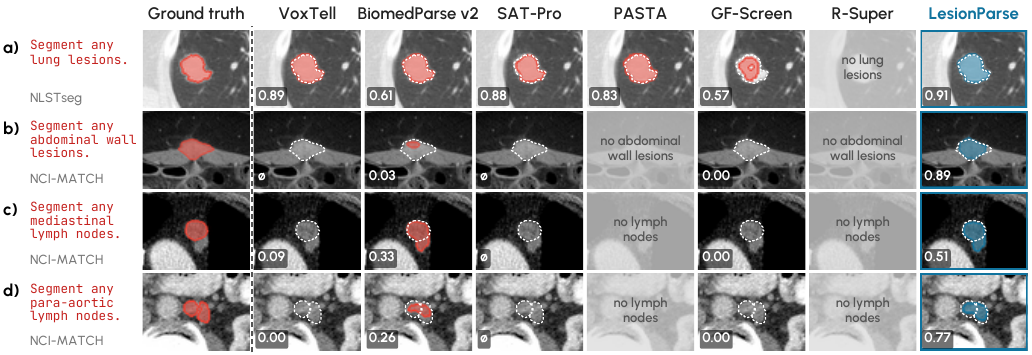}
  \caption{\textbf{Additional qualitative results} on NLSTseg and NCI-MATCH
  (layout of \cref{fig:qualitative} of the main paper). R-Super covers none of
  these lesion types and PASTA only lung lesions (grey). \method{} matches the best baseline on a large
  lung lesion and delineates three lesions that the baselines miss or capture
  only partially.}
  \label{fig:supp_more_qualitative}

  \vspace{3mm}
  \captionsetup{type=figure}%
  \includegraphics[width=0.93\textwidth]{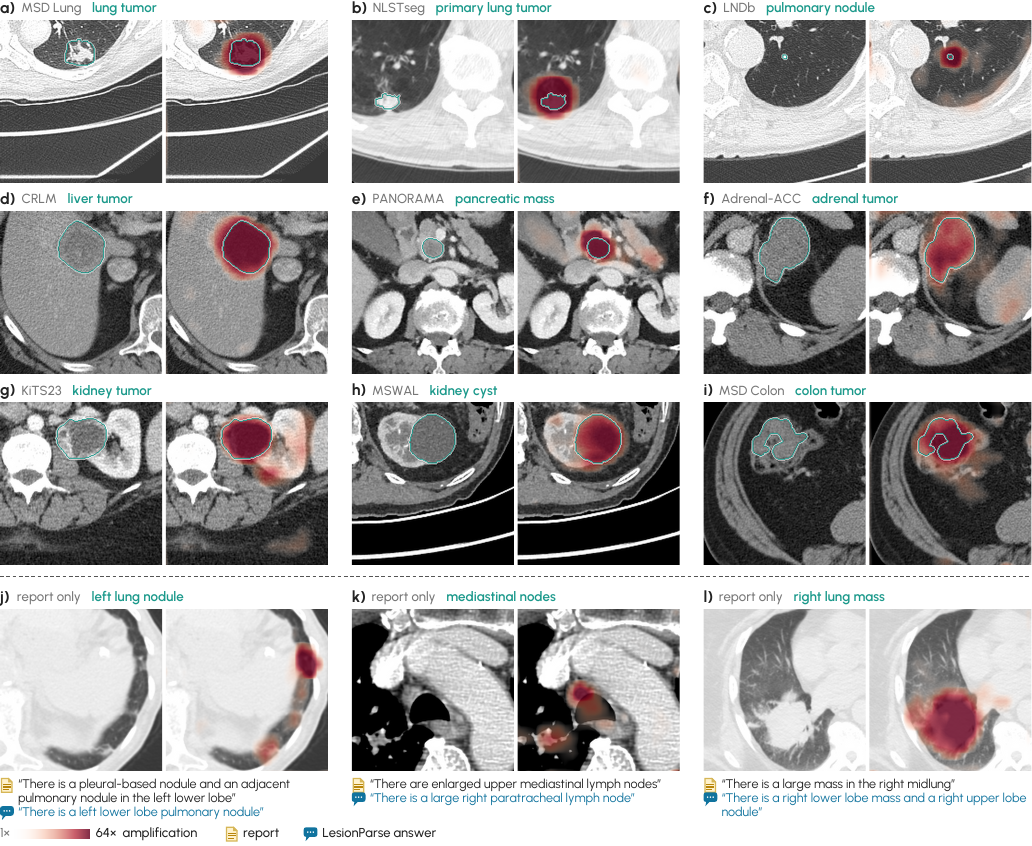}
  \caption{\textbf{The gate follows the request across datasets.} Fine-scale
  gate for one request per crop, with the requested target outlined.
  \textit{a--i)} Nine public datasets. \textit{j--l)} CTs with only a report: the
  gate focuses on an abnormality consistent with the reported finding.}
  \label{fig:supp_gate_datasets}
\end{figure*}

\Cref{fig:supp_more_qualitative} shows four further public requests in the
layout of \cref{fig:qualitative} of the main paper.\\

\noindent Across organs and datasets, the gate localizes the requested lesion
(\cref{fig:supp_gate_datasets}): over 96 scored public crops from 15 datasets,
the median gate inside the requested lesion is $22$--$304\times$ the crop mean
per dataset.\\

\begin{figure*}[t]
  \centering
  \includegraphics[width=\textwidth]{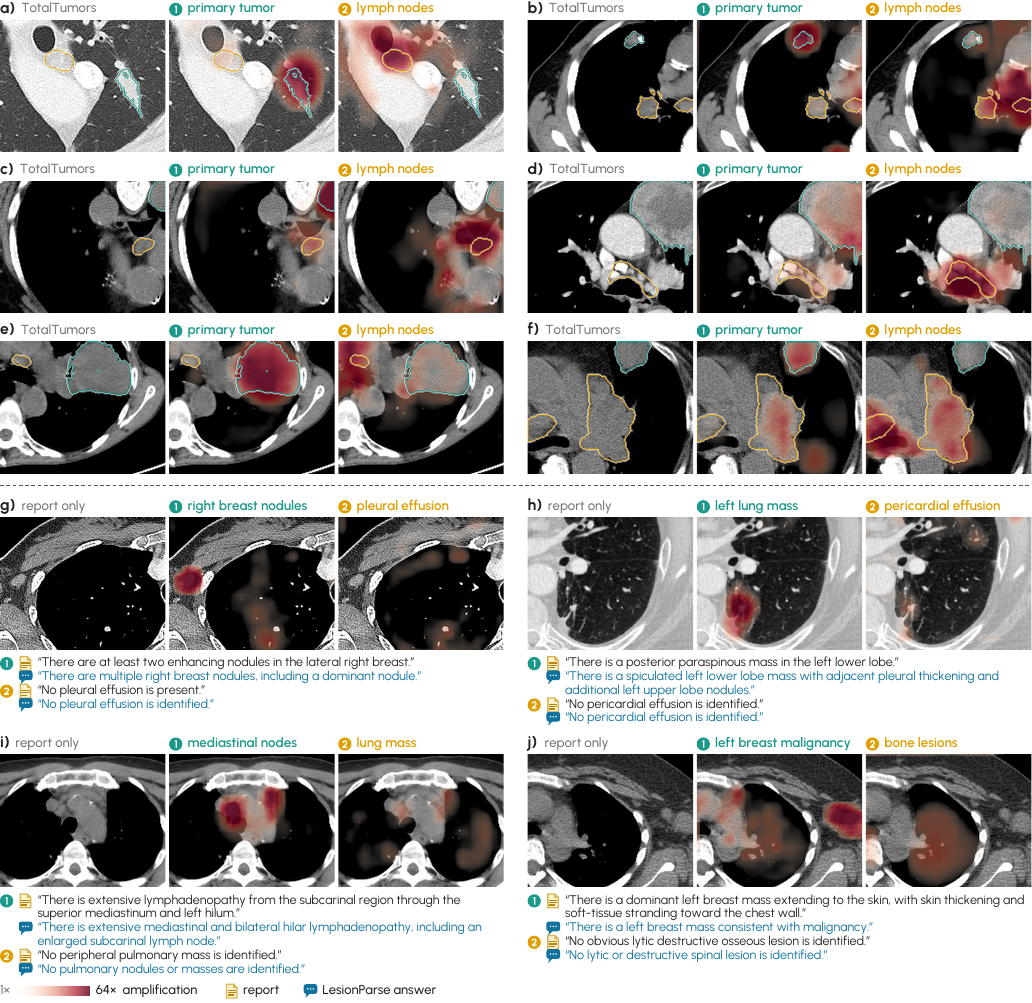}
  \caption{\textbf{Further gate maps of \method{}} (layout of
  \cref{fig:gate_requests} of the main paper). \textit{a--f)} \tumordata{} crops with
  two annotated targets: the amplification follows the request. \textit{g--j)}
  CTs with only a report, with the reference and the generated answer.}
  \label{fig:supp_gate_requests}
\end{figure*}

\noindent \Cref{fig:supp_gate_requests} extends \cref{fig:gate_requests} of the main paper.
In each \tumordata{} crop with an annotated primary tumor and an involved lymph
node (\textit{a--f}), the amplification follows the requested target. On CTs
with only a report (\textit{g--j}), the gate fires on a breast nodule, a lung
mass, mediastinal lymphadenopathy, and a breast mass, consistent with the
report, and every generated answer matches the presence or absence of the
reported finding.\\

\clearpage
\section{Controlled Experiments}
\label{sec:supp_gate_ablation}

All controlled models start from the same pretrained weights as the final
model. Within each
comparison, they share the annotated pool, seed, and learning-rate schedule
and are evaluated with their final checkpoint. ID denotes the 99 dataset--target
groups from held-out cases of the main training pool, and OOD denotes the
20 groups of the seven benchmark cohorts, scored on full
volumes. Dice is averaged within each group and then across groups. 95\% intervals
come from a paired bootstrap over scans (Bayesian for these group means,
stratified by cohort for the seven-cohort mean).

\begin{table}[t]
  \centering
  \small
  \setlength{\tabcolsep}{3.5pt}
  \begin{tabular}{@{}lcccc@{}}
    \toprule
    & & \multicolumn{2}{c}{Crops per step} & Annotated\\
    \cmidrule(lr){3-4}
    Model & Training & Mask & Report & pool\\
    \midrule
    \multicolumn{5}{@{}l}{\textit{Gates} (\cref{tab:answers})}\\
    \quad Ungated, + gates & 15\% & 4.8$^*$ & 11.2$^*$ & main\\
    \multicolumn{5}{@{}l}{\textit{Reports} (\cref{tab:ablations})}\\
    \quad Masks only & 15\%, 50\% & 12 & -- & main\\
    \quad + reports & 15\%, 50\% & 12 & 12 & main\\
    \quad Masks only & 100\% & 12 & -- & expanded\\
    \quad + reports & 100\% & 12 & 6 & expanded\\
    \midrule
    \method{} (\cref{tab:main_results}) & 100\% & 7.2$^*$ & 16.8$^*$ & main\\
    \bottomrule
  \end{tabular}
  \caption{\textbf{How the models of the main paper are trained.} Training:
  share of the full 500K-step schedule. Mask: CT crops with a lesion mask and
  a templated question. Report: CT crops with a report-derived question and
  answer. $^*$Average, as each crop is a mask crop with probability 0.3. Main
  pool: 21,693 annotated volumes. Expanded: 39,909, including
  CancerVerse~\cite{li2026cancerverse}.}
  \label{tab:supp_ablation_setup}
\end{table}

\subsection{Question-conditioned gating}
The two models of \cref{tab:answers} of the main paper train for 15\% of
the full schedule with a batch of 16 instead of 24. Like \method{}, they draw
30\% annotated and 70\% report examples, so they see fewer mask examples than
any report pair (\cref{tab:supp_ablation_setup}), which explains their lower
absolute Dice. Both
use the visual adapter of \cref{sec:method} of the main paper with 512 visual
tokens from the $24^3$, $12^3$, and $6^3$ grids. The ungated model is identical
except that the gate is the identity and the question-only pass is skipped.
Gating improves the seven-cohort benchmark mean by $+4.16$ $[2.23, 6.09]$ and
ID/OOD Dice by $+3.90$ $[1.62, 6.37]$ and $+4.24$ $[2.91, 5.60]$. It adds 0.75M
parameters and about 10\% training time.

\paragraph{Gating and the answers}
\Cref{tab:supp_gating_answers} extends \cref{tab:answers} of the main paper
for the same matched pair. Gating improves agreement with the reports on all
metrics, most of all recall ($+3.6$), so gated answers miss fewer reported
findings. They also depend more on the image: an empty volume removes more of
their agreement with the report, and a crop with the opposite lesion status
changes the answer half again as often (29.9\% vs.\ 19.8\%). The image swap
uses the annotated in-distribution panel of \cref{sec:supp_vqa}: each of 926
lesion-presence questions is asked again on a donor crop whose voxel
annotation has the opposite lesion status, and a change is a flip of the
present/absent answer. On the same panel, \method{}, trained on the full
schedule, changes 74\% of its answers.

\begin{table}[h]
  \centering
  \small
  \setlength{\tabcolsep}{3pt}
  \begin{tabular}{lccc}
    \toprule
    & Ungated & + gates & $\Delta$ [95\% CI]\\
    \midrule
    \multicolumn{4}{l}{\textit{Private reports (3,132 questions, 250 CT studies)}}\\
    RadFact precision & 61.0 & 61.8 & $+0.9$ $[-0.4, 2.2]$\\
    RadFact recall & 58.0 & 61.6 & $+3.6$ $[2.4, 4.8]$\\
    RadFact F1 & 59.4 & 61.7 & $+2.3$ $[1.1, 3.4]$\\
    METEOR & 50.9 & 51.8 & $+0.9$ $[0.2, 1.5]$\\
    ROUGE-L & 55.6 & 56.5 & $+0.8$ $[0.1, 1.5]$\\
    \midrule
    \multicolumn{4}{l}{\textit{Image dependence}}\\
    F1 drop on empty CT & 41.0 & 53.9 & $+12.9$ $[10.8, 15.2]$\\
    Image swap, \% changed & 19.8 & 29.9 & $+10.2$ $[6.9, 13.3]$\\
    \bottomrule
  \end{tabular}
  \caption{\textbf{Gating and the answers} (matched pair of
  \cref{tab:answers} of the main paper, paired 95\% intervals). Gates
  improve agreement with the reports and make the answers depend more on the
  image.}
  \label{tab:supp_gating_answers}
\end{table}

\subsection{Reports at three training lengths}
\label{sec:supp_report_1000}
Each pair in \cref{tab:ablations} of the main paper consists of a mask-only
model and a twin that additionally learns from reports
(\cref{tab:supp_ablation_setup}). To keep the number of mask examples fixed within a
pair, every step contains exactly $P=12$ of them, and the $R$ report examples
are added rather than replacing them. Both models share the annotated pool,
sampling, seed, initialization, and schedule, and weight the two QA terms
with $\lambda_{\mathrm{ann}}=\tfrac12$ and $\lambda_{\mathrm{rep}}=\tfrac{R}{2P}$
(\cref{sec:supp_implementation}). The two shorter pairs stop the
schedule early. The full-length pair trains for all 500K steps on the expanded
pool with 12 mask and 6 report examples per step, as in
\cref{sec:supp_factorial}. As none of these models samples its examples like
\method{}, the full-length report model reaches 44.2 Dice on the seven cohorts
rather than the 45.1 of \method{} in \cref{tab:main_results} of the main paper.\\

\noindent On the benchmark, reports improve the seven-cohort mean at all three lengths,
by $+3.50$ $[1.55, 5.52]$, $+1.20$ $[-1.06, 3.45]$, and $+3.80$
$[1.87, 5.71]$, and the per-target mean by $+1.40$ $[-0.35, 3.06]$, $+3.27$
$[1.33, 5.23]$, and $+2.64$ $[0.86, 4.48]$. The ID gain shrinks with training
length, from $+3.58$ $[1.15, 6.17]$ to $+0.62$ $[-2.34, 2.84]$ and $+0.16$
$[-1.85, 2.45]$. Reports also sharpen the fine-scale ($24^3$) gate of the 50\% pair: over 207
lesion-containing crops of held-out and benchmark scans, the mean gate inside
the lesion exceeds that in the rest of its organ $19.0\times$ instead of
$13.8\times$ ($+5.3$ $[4.2, 6.3]$).

\subsection{All combinations of gates and reports}
\label{sec:supp_factorial}
To test how gating and reports interact, we train four models that cover all
combinations of both components and a fifth that blocks the visual pathway of report supervision
(\cref{tab:supp_factorial}). All five share the expanded annotated pool
(\cref{tab:supp_ablation_setup}), 12 mask and 0 or 6 report examples per step,
and a separate short schedule of 75K steps. ID covers the 107 held-out groups of
the expanded pool, and OOD covers the 20 targets of the seven benchmark cohorts, as
in the 20-target benchmark of \cref{tab:answers} of the main paper. In the stop-gradient arm,
the visual tokens of report examples are detached, so report answers no longer
send gradients into the image encoder and the gate projections. RadFact is the
answer F1 on the 3,132 held-out questions of \cref{sec:supp_vqa}.

\begin{table}[h]
  \centering
  \small
  \setlength{\tabcolsep}{4pt}
  \begin{tabular}{ccccc}
    \toprule
    & & \multicolumn{2}{c}{Segmentation} & Answers\\
    \cmidrule(lr){3-4}\cmidrule(lr){5-5}
    Gates & Reports & ID & OOD & RadFact\\
    \midrule
    -- & -- & 51.5 & 31.2 & --\\
    -- & \checkmark & 52.1 & 33.7 & 60.6\\
    \checkmark & -- & 50.7 & 33.8 & --\\
    \rowcolor{gray!10}
    \checkmark & \checkmark & \textbf{53.4} & \textbf{35.2} & \textbf{61.3}\\
    \midrule
    \checkmark & stop-grad. & 50.8 & 34.0 & 58.2\\
    \bottomrule
  \end{tabular}
  \caption{\textbf{All combinations of gates and reports}, trained for 75K
  steps on the expanded pool (Dice averaged over targets, RadFact answer F1).
  ID: held-out scans of the expanded pool (107 targets). OOD: the seven benchmark
  cohorts. Each component improves OOD Dice on its own, and the model with
  both is best on every metric. When report answers can no longer update the
  image encoder and gates (stop-grad.), most of the report gain is lost.}
  \label{tab:supp_factorial}
\end{table}

\noindent Each component improves out-of-distribution segmentation on its own: reports
by $+2.5$ $[0.9, 4.3]$ and gates by $+2.6$ $[1.1, 4.2]$ OOD Dice relative to
the model with neither. Trained on masks alone, gates leave ID Dice unchanged
($-0.7$ $[-2.7, 1.1]$). Their ID gain in \cref{tab:answers} of the main
paper arises with report supervision, which also sharpens the gate
(\cref{sec:supp_report_1000}). The full model is best on all metrics ($+1.9$ ID and $+4.0$ OOD Dice over the model with neither). Stopping the visual gradients of report examples lowers Dice on every
metric and removes nearly the entire ID gain that reports bring to the gated
model ($-2.5$ $[-4.4, -0.6]$ of $+2.6$ $[0.5, 4.8]$): \textit{report supervision
improves segmentation by shaping the shared visual features, not merely by
training the language model.} The same holds for the answers: stopping the
visual gradients lowers RadFact F1 by $3.1$ $[2.1, 4.0]$.
\section{Answer Quality and Image Dependence}
\label{sec:supp_vqa}

\method{} answers before it segments: the mask is decoded after the answer,
so a correct answer guides it to the requested lesion, and a wrong one can
mislead it. The answers are also how reports reach the segmentation features.
We therefore test whether they follow the image.

\paragraph{Protocol}
We evaluate on 3,132 report-derived questions about 250 CT studies held out
from training. Each question is
answered greedily from an anatomy-guided crop built as in training. Following
RadFact~\cite{bannur2024maira2}, an LLM judge checks entailment in both
directions, generated answer given reference (logical precision) and reference
given generated answer (logical recall), with F1 as their harmonic mean. We
replace the original Llama-3-70B-Instruct judge with the more capable
GPT-5.6-sol. As answers are short, each is judged as one unit, and the judge sees the
question so that it assesses clinical equivalence rather than formal
entailment. The judge scores content, not phrasing: when the CT is replaced
by an empty volume, the answers of the same model drop from 67.1 to 7.7 F1.
ROUGE-L and METEOR, which involve no LLM, rank the
models exactly as RadFact does
(\cref{tab:supp_vqa,tab:supp_gating_answers}). Failed or truncated generations
score zero, and 95\% intervals use a paired bootstrap over studies. We
evaluate the 50\% pair of \cref{tab:ablations} of the main paper and
\method{}.

\begin{table}[h]
  \centering
  \footnotesize
  \setlength{\tabcolsep}{2pt}
  \begin{tabular}{lccccccc!{\vrule width 0.8pt}c}
    \toprule
    & \multicolumn{5}{c}{RadFact} & & & \textit{Control:}\\
    \cmidrule(lr){2-6}
    Model & Prec. & Rec. & F1 & Normal & Find. & R-L & MET. & \textit{empty}$\downarrow$\\
    \midrule
    Masks only & 34.4 & 32.3 & 33.3 & 49.3 & 11.7 & 28.8 & 24.0 & \textit{17.3}\\
    + reports & 63.9 & 64.1 & 64.0 & 74.2 & 49.7 & 58.6 & 54.4 & \textit{20.1}\\
    \midrule
    \rowcolor{gray!10}
    \method{} & \textbf{67.4} & \textbf{66.8} & \textbf{67.1} & \textbf{79.1} & \textbf{50.6} & \textbf{60.5} & \textbf{56.0} & \textbf{\textit{7.7}}\\
    \bottomrule
  \end{tabular}
  \caption{\textbf{Answer quality on held-out CT studies} (\%). Masks only
  and + reports: the 50\% pair of \cref{tab:ablations} of the main paper,
  trained with the same number of mask crops. Normal and Find.: questions
  whose reference states a normal finding or a finding. \textit{Control}:
  RadFact F1 when the CT is replaced by an empty volume. Reports nearly double the answer F1,
  and \method{} is best on every metric.}
  \label{tab:supp_vqa}
\end{table}

\paragraph{Results}
The 3,132 questions split into 1,795 whose reference states a normal finding
(Normal) and 1,337 that state a finding (Find.). Both models of the 50\% pair
are trained with the same number of mask crops. The masks-only model has
learned only the templated answers of the mask data and thus shows what this
answer format alone achieves: 33.3 F1, and 11.7 on findings. Adding reports
raises these to 64.0 and 49.7, turning the language interface into a faithful
reader of the scan. \method{} reaches 67.1 F1 ($[65.3, 68.9]$) and gives the
best answers on every metric.

\paragraph{Image dependence}
To test whether answers come from the image or from language priors, we
replace the input crop while keeping the question fixed. On an empty volume,
the agreement of \method{} with the reports collapses from 67.1 to 7.7 F1
(\textit{Control} in \cref{tab:supp_vqa}), and it answers ``absent'' to 96\%
of in-distribution questions. On an in-distribution panel with voxel
annotations (926 lesion-presence questions), we show a donor crop with the
opposite lesion status: \method{} flips its answer in 74\% of cases and
remains accurate on the donor crop, with an F1 of 80.1 for its present/absent
answers against the donor's annotation.
\section{Public Datasets and Source Tasks}
\label{sec:supp_sources}

\cref{tab:source_inventory} lists the public source tasks of the annotated
pool. Each training source is split by case into five folds. The models train on
four (80\%), and the in-distribution (ID) results of the controlled
experiments (\cref{sec:supp_gate_ablation}) are computed on held-out cases of
the fifth. The 47 training entries contribute 21,553 image--label references, and \tumordata{} adds 140 training series (21,693 in total). Four lesion-free control cohorts contribute empty lesion targets. Evaluation-only resources have zero training entries.

\begin{table*}[p]
  \centering
  \small
  \setlength{\tabcolsep}{5pt}
  \renewcommand{\arraystretch}{0.96}
  \begin{tabularx}{\textwidth}{YYrr}
    \toprule
    Dataset / source task & Annotation used & Assembled & Training\\
    \midrule
    MSD Liver~\cite{ds_msd_source,antonelli2022msd} & Liver tumors & 131 & 104\\
    MSD Lung~\cite{ds_msd_source,antonelli2022msd} & Lung tumors & 63 & 50\\
    MSD Pancreas~\cite{ds_msd_source,antonelli2022msd} & Pancreatic tumors & 281 & 224\\
    MSD Hepatic Vessel~\cite{ds_msd_source,antonelli2022msd} & Liver tumors & 303 & 242\\
    MSD Colon~\cite{ds_msd_source,antonelli2022msd} & Colon tumors & 126 & 100\\
    LIDC-IDRI~\cite{ds_lidc} & Pulmonary nodules & 1,010 & 808\\
    StructSeg2019, nasopharynx~\cite{ds_structseg} & Gross tumor volumes & 50 & 40\\
    StructSeg2019, lung~\cite{ds_structseg} & Gross tumor volumes & 50 & 40\\
    COVID-19-20~\cite{ds_covid19_ct,ds_covid19_20} & Lung infection & 199 & 159\\
    LNQ2023~\cite{ds_lnq} & Pathological lymph nodes & 100 & 80\\
    KiPA22~\cite{ds_kipa22,ds_kipa_method} & Kidney tumors & 70 & 56\\
    TriALS~\cite{elbatel2026trials} & Liver lesions, all phases and pseudolabels & 240 & 192\\
    LNDb~\cite{ds_lndb} & Pulmonary nodules & 236 & 188\\
    Adrenal-ACC-Ki67-Seg~\cite{ds_adrenal_acc} & Adrenocortical carcinoma & 52 & 41\\
    HCC-TACE-Seg~\cite{ds_hcc_tace} & Hepatocellular carcinoma & 65 & 52\\
    RIDER Lung CT~\cite{ds_rider_lung} & Lung tumors & 58 & 46\\
    Colorectal-Liver-Metastases~\cite{ds_colorectal_liver_metastases} & Liver metastases & 171 & 136\\
    PANORAMA~\cite{ds_panorama} & Pancreatic lesions & 482 & 385\\
    WAW-TACE~\cite{ds_waw_tace} & Hepatocellular carcinoma & 114 & 91\\
    FUMPE~\cite{ds_fumpe} & Pulmonary emboli & 35 & 28\\
    3D-IRCADb~\cite{ds_3dircadb} & Abdominal lesion labels & 20 & 16\\
    FLARE23~\cite{ds_flare23} & Abdominal lesion union & 50 & 40\\
    PancancerCTSeg, esophageal subset~\cite{ds_pancancer_resource,bassi2025radgpt} & Esophageal tumors & 154 & 123\\
    KiTS23~\cite{ds_kits23,ds_kits_reference} & Kidney tumors and cysts & 489 & 391\\
    AutoPET II~\cite{ds_autopet} & Whole-body lesion union & 1,014 & 811\\
    AutoPET IV / Longitudinal-CT~\cite{ds_autopet_longitudinal} & Longitudinal lesion union & 659 & 527\\
    CPTAC-HNSCC~\cite{ds_cptac_hnscc} & Site-specific lesions and label unions & 190 & 152\\
    RADCURE~\cite{ds_radcure} & Head-and-neck gross tumor volumes & 3,199 & 2,559\\
    MSWAL~\cite{ds_mswal} & Abdominal lesion classes & 484 & 387\\
    NCI-MATCH/EAY131~\cite{eay131_annotations} & Selected lesions and nodal stations & 2,610 & 0\\
    NLSTseg~\cite{chen2025nlstseg} & Primary lung tumors and nodules & 100 & 0\\
    PanTS~\cite{li2025pants} & Pancreatic tumors & 2,018 & 1,614\\
    RECIST~\cite{ds_recist} & Selected lesions and nodal stations & 58 & 46\\
    Spinal multiple myeloma~\cite{ds_myeloma} & Dual-energy CT lesion labels & 576 & 456\\
    TumorMap-Lung~\cite{tumormap_lung} & Primary and metastatic lung lesions & 67 & 0\\
    PLC-CECT~\cite{ds_plc_cect} & Primary liver cancer & 1,444 & 1,155\\
    HECKTOR2022~\cite{ds_hecktor2022} & Primary head-and-neck tumors and nodes & 524 & 419\\
    INSTANCE~\cite{ds_instance} & Intracranial hemorrhage & 100 & 80\\
    TotalSegmentator liver lesions~\cite{ds_liver_lesions} & Liver lesions & 842 & 673\\
    TotalSegmentator kidney cysts~\cite{ds_totalseg_v2_data,wasserthal2023totalsegmentator} & Kidney cysts & 99 & 79\\
    WORC colorectal liver metastases~\cite{worc_crlm} & Liver metastases & 77 & 0\\
    WORC melanoma~\cite{ds_worc_melanoma} & Melanoma lung metastases & 103 & 82\\
    AbdomenAtlas 3~\cite{bassi2025radgpt} & Four-organ lesion labels & 9,262 & 7,409\\
    COVID-19 CT Lung~\cite{ds_covid19_lung} & Lung infection & 10 & 8\\
    PleThora~\cite{ds_plethora,ds_nsclc_radiomics} & NSCLC-associated pleural effusion & 78 & 62\\
    NSCLC-Radiomics~\cite{ds_nsclc_radiomics} & Lung tumors & 503 & 402\\
    TotalSegmentator effusions~\cite{ds_effusions} & Pleural and pericardial effusions & 600 & 480\\
    QUADRA~\cite{ds_quadra} & Healthy-control empty targets & 96 & 76\\
    Pancreas-CT~\cite{ds_pancreas_ct,ds_deeporgan} & Control empty targets & 80 & 64\\
    CT Colonography~\cite{ds_colonography} & Polyp-free control empty targets & 435 & 348\\
    CHAOS CT~\cite{ds_chaos,ds_chaos_donors,ds_chaos_data} & Liver-donor control empty targets & 40 & 32\\
    \midrule
    Total & 51 source-task entries & 29,817 & 21,553\\
    \bottomrule
  \end{tabularx}
  \caption{\textbf{Public annotated sources.} Counts are image--label
  references, not independent patients. Assembled: references collected from
  each source. Training: those in the four training folds (zero for
  evaluation-only cohorts). PanTS: scans with pancreatic tumors and an equal
  number of randomly drawn scans without.}
  \label{tab:source_inventory}
\end{table*}
\onecolumn
\section{Report Extraction Prompt}
\label{sec:supp_prompts}
\definecolor{promptbg}{HTML}{F2F2F2}
\definecolor{promptrule}{HTML}{BFBFBF}
\lstdefinestyle{prompt}{basicstyle=\ttfamily\scriptsize, breaklines=true,
  columns=fullflexible, keepspaces=true, frame=single, framesep=4pt,
  backgroundcolor=\color{promptbg}, rulecolor=\color{promptrule}}
GPT-5.6-sol receives the following system and user instructions for every
report (\cref{sec:supp_reports}). The user instructions are abridged here:
[\ldots] marks omitted text, mostly rules for specific regions and anatomical
labels, and the complete prompt is released with the code. At extraction
time, the user instructions are followed by the 38-region ontology, the 117
TotalSegmentator labels allowed as anchors, and the report text.

\paragraph{System instructions}
\begin{lstlisting}[style=prompt]
You extract CT-localizable oncology training records from radiology reports.
Return only strict JSON. Do not hallucinate anatomy or cancer findings.
The model consuming the answer sees CT image patches only. PET uptake, SUV values, radiotracer activity, procedure details, patient history, and interval/comparison language must never appear in answer_text.
\end{lstlisting}

\paragraph{User instructions (abridged)}
\begin{lstlisting}[style=prompt]
Create a comprehensive list of region-scoped records. Use only region_id values from the ontology.
Prefer the most specific applicable direct-organ or lymph-node-station region. Do not use a broad proxy when a named organ or organized nodal station matches the report text.
The ontology rows define allowed region_id values and broad default anchor labels, not label allowlists. Select record-specific ts_labels and proxy_ts_labels from the complete available_totalsegmentator_labels list. Never invent a label. ts_labels are directly visible structures named or clearly involved in the finding; proxy_ts_labels are nearby sampling anchors when the actual target lacks a direct label. [...]

Include:
- primary tumors, metastases, suspicious malignant nodules/masses/thickening, tumor thrombus, and suspicious or malignant lymph nodes;
- explicit healthy/negative anatomy statements such as "lungs are clear", "liver is normal", "no adenopathy", or "no pathologic skeletal activity";
- every explicit image-localizable lesion or tumor mimic, without requiring suspected malignancy. This includes stones/calculi, focal calcifications or calcified lesions, cysts, granulomas, scarring/fibrosis, effusions, pneumothorax, fluid collections, infectious/inflammatory opacities, benign tumors such as hemangiomas, sclerotic lesions, and bone islands;
- explicit absence of clinically meaningful targets such as mass, nodule, lesion, calculus, effusion, or adenopathy;
- explicit poor visualization or nonvisibility of a named organ/region.
- explicit report-stated anatomical absence, including an organ described as surgically absent or surgically removed. Preserve that distinction in answer_text.

Do not include:
[...]
- repetitive trivial normal statements that add no useful target supervision;
- PET/SUV/radiotracer wording in answer_text;
- procedure/history-only information in answer_text, including biopsy success, biopsy targeting, needles, specimens, sedation, fiducial placement, treatment device placement, or "amenable to biopsy". A report-stated surgically absent or surgically removed organ is an exception because it describes the current anatomy;
- temporal wording such as new, increased, decreased, stable, unchanged, prior, previously, compared;
[...]

prompt_text rules:
- GPT must generate short, focused prompts that name the structure and, when useful, the disease class being assessed. Vary neutral prompt verbs slightly without changing meaning, e.g. "Review the right lung for pulmonary nodule.", "Evaluate the liver for tumor involvement.", [...]
- For report-stated nonvisualization or surgical absence, use an ordinary diagnostic target that does not reveal the answer. Mix anatomically appropriate prompts such as "Assess the appendix for abnormality.", "Review the gallbladder for lesion.", and "Evaluate the uterus for mass." Do not ask about visualization, visibility, current anatomy, anatomical presence, surgical status, or presence/absence.
- Prompts may be broader than the answer, but not narrower or answer-leaking. Do not put rare, case-specific sites in prompt_text just because they appear in the report. [...]
- It is acceptable to include report-stated substructure/disease categories when they define the task, such as calvarium, adenopathy, mass, nodule, tumor, hemorrhage, or infarction. For lungs, use left/right lung rather than upper/lower lobe in the prompt; keep lobe detail in answer_text.
[...]
- Use laterality in prompts for large paired organs or truly separated structures such as lung, kidney, adrenal gland, femur, or humerus. Use side-specific kidney prompts for both positive and healthy/negative side-specific kidney statements so laterality does not reveal answer polarity; [...]
[...]
- Ask one target class per prompt. Avoid bundled prompts such as "mass, hydronephrosis, or other abnormality", "hernia or mass", "degenerative change or metastatic lesion", or "enlargement or mass"; prefer the tumor-relevant target only when the answer actually addresses that target.
- The prompt target and answer target must agree. If prompt_text asks for a specific finding class, answer_text must address that same class, not a different present or absent finding. [...]
[...]
- For spine/vertebral positives, do not reveal the exact vertebral level in prompt_text. Use a rough region such as cervical spine, thoracic spine, lumbar spine, sacrum, or spine; keep the exact level in answer_text and evidence_span.
- Do not include answer-leaking phrasing like "focusing on the known mass" or "targeted for biopsy";
- do not ask yes/no questions that reveal the answer;
- do not copy the answer wording into the prompt.
- Positive and negative prompt style must be indistinguishable. Do not make healthy prompts longer or broader than positive prompts.

answer_text rules:
- Make it close to report language, but remove PET/SUV/radiotracer and temporal/comparison wording.
- Keep only CT-visible morphology and anatomy. For "Successful CT-guided biopsy of a left upper lobe pulmonary mass", answer "There is a left upper lobe pulmonary mass".
- Remove measurements and numeric sizes from answer_text [...]. Keep useful qualitative descriptors and morphology: write "There is a cystic nodule in the right thyroid lobe with peripheral calcification", "There is an enlarged right axillary lymph node", or "The main pulmonary artery is mildly enlarged" rather than including cm/mm dimensions. evidence_span may keep exact measurements from the report.
[...]
- For healthy negatives, use one short finding per record, preferably 3-12 words: "The lungs are clear", "Calvarium is intact", or "No thoracic adenopathy is identified".
[...]
- Split compound normal reports into separate concise records only for clinically meaningful targets. Do not generate many easy negatives from one sentence; for example, do not create separate records for both "no herniation" and "no midline shift" when one mass-effect record is sufficient.
[...]
- Keep answer_text concise, usually <=30 words. For positives, describe CT-visible morphology and location, but not numeric size: "There is a cavitary nodule in the right upper lobe suspicious for malignancy". If several same-type lesions are listed, summarize the distribution without numeric measurements.

Record grouping rules:
- The preferred unit is one region plus one question-target family plus one compatible crop context, not necessarily one report sentence or one individual finding.
- Before returning JSON, combine findings that would otherwise produce the same or nearly identical question and use the same or anatomically similar crop anchors. Similar anchors include different lobes of the same side-specific lung, lesions within the same compact organ, and nearby vertebrae in the same spine region such as T8, T11, and T12.
[...]
- Do not combine different target families such as pulmonary nodules with pleural effusion, renal calculus with renal mass, adenopathy with non-nodal mediastinal soft tissue, or osseous lesions with degenerative disk disease.
[...]
- When grouped findings have different statuses, use the strongest status in this order: positive_target, uncertain, hard_negative_mimic, non_tumor_abnormality, healthy_negative. If any grouped finding is positive_target, the combined record is positive_target.

Additional record fields:
[...]
- visibility_region_name is the organ or anatomical region that must be present for the report answer to apply, e.g. "right lung", "liver", "right kidney", "thoracic spine", or "heart and pericardium". Never use the finding itself as the visibility region.
- not_visible_answer_text is a canonical grammatical sentence naming that organ/region, e.g. "The right lung is not visible.", "The liver is not visible.", or "The heart and pericardium are not visible." Never write "Gallstones are not visible" or otherwise imply that crop absence means the finding is absent.
- not_visible_answer_text is an alternate answer for a later wrong-crop sampling stage. Keep the normal report-derived answer in answer_text.
[...]

Status and localization rules:
- positive_target means an actual CT-visible tumor/lesion target: malignant or suspicious mass, nodule, metastasis, lytic/destructive lesion, suspicious adenopathy, or carcinomatosis, pleural-based tumor, suspicious breast/chest-wall lesion, or tumor thrombus. [...]
- limited_or_not_visible means the relevant target is not adequately assessable on CT/image because of incomplete coverage, poor visualization, lack of contrast, PET-only/no CT correlate, nondiagnostic evaluation, or only partially imaged anatomy. Do not use it for a CT-visible nodule merely because it is small.
- uncertain is for genuinely indeterminate tumor relevance or uncertain malignant interpretation, such as consolidation/scarring or infiltrative opacity where neoplasm cannot be excluded, or borderline nodes without suspicious/pathologic language.
- hard_negative_mimic includes visible benign or inflammatory lesion-like findings useful for tumor discrimination, including stones, focal calcifications, cysts, scars, granulomas, effusions, inflammatory opacities, hemangiomas, and bone islands. These are generally tumor_lesion_relevant=true even though they are not positive_target.
[...]
- Labels must follow the most precise anatomy in answer_text/evidence_span, not the broader prompt. For direct-label anatomy such as spine, ribs, and bones, keep the exact site in answer_text/evidence_span so downstream code can assign the specific TS label: L2 -> vertebrae_L2, T5 -> vertebrae_T5, right first rib -> rib_right_1. [...]
- For direct regions, emit the smallest applicable ts_labels subset. For proxy regions, proxy_ts_labels is optional localization help, not a required copy of the ontology. Select conservative labels from the complete available list when answer_text/evidence_span names a specific site or nearby anatomy can be safely inferred. If no safe subset is possible, use [] rather than a broad misleading set.
- Proxy example: perisigmoid nodularity -> colon, urinary_bladder, small_bowel.
[...]

Return JSON with schema_version="simple_region_v1", source_id, a short report_summary, records, and quality_warnings.
\end{lstlisting}
\twocolumn

\end{document}